\documentclass[11pt]{article}

\usepackage[preprint]{acl}

\usepackage{times}
\usepackage{latexsym}
\usepackage[T1]{fontenc}
\usepackage[utf8]{inputenc}
\usepackage{microtype}
\usepackage{inconsolata}
\usepackage{graphicx}
\usepackage{subcaption}
\usepackage{booktabs}
\newcommand{\tabsmall}{\fontsize{9pt}{11pt}\selectfont}
\newcommand{\tabfoot}{\fontsize{8pt}{9.5pt}\selectfont}

\usepackage{amsmath}
\usepackage{amssymb}
\usepackage{mathtools}
\usepackage{amsthm}
\usepackage{multirow}
\usepackage{pifont}
\usepackage{fontawesome5}
\usepackage{enumitem}
\usepackage{xspace}
\usepackage{placeins}
\usepackage[most]{tcolorbox}
\usepackage[capitalize,noabbrev]{cleveref}

\theoremstyle{plain}
\newtheorem{proposition}{Proposition}

\newcommand{\circlefir}{\ding{202}}
\newcommand{\circlesec}{\ding{203}}
\newcommand{\circlethi}{\ding{204}}

\definecolor{PromptFrame}{RGB}{52,101,164}
\definecolor{PromptBack}{RGB}{245,248,252}
\definecolor{SlotBlue}{RGB}{43,90,155}
\newtcolorbox{promptbox}[2][]{enhanced, breakable,
  colframe=PromptFrame, colback=PromptBack, colbacktitle=PromptFrame, coltitle=white,
  fonttitle=\bfseries\small, title={#2}, boxrule=0.5pt, arc=1.5pt,
  left=4pt, right=4pt, top=3pt, bottom=3pt, toptitle=1pt, bottomtitle=1pt,
  fontupper=\ttfamily\footnotesize\raggedright, before skip=4pt, after skip=4pt, #1}
\newtcolorbox{longpromptbox}[2][]{enhanced, breakable,
  colframe=PromptFrame, colback=PromptBack, colbacktitle=PromptFrame, coltitle=white,
  fonttitle=\bfseries\small, title={#2}, boxrule=0.5pt, arc=1.5pt,
  left=4pt, right=4pt, top=3pt, bottom=3pt, toptitle=1pt, bottomtitle=1pt,
  fontupper=\ttfamily\scriptsize\raggedright, before skip=4pt, after skip=4pt, #1}
\newcommand{\slot}[1]{\textcolor{SlotBlue}{\{#1\}}}
\definecolor{EvalText}{RGB}{43,90,155}     %
\definecolor{EvalFill}{RGB}{233,240,251}   %
\definecolor{EvalPanel}{RGB}{245,248,253}  %
\definecolor{EvalLine}{RGB}{175,195,227}   %
\definecolor{InkText}{RGB}{40,53,67}       %
\newtcolorbox{codebox}[1]{enhanced, colback=EvalPanel, colframe=EvalLine, colbacktitle=EvalFill, coltitle=EvalText,
  title={#1}, fonttitle=\sffamily\bfseries\footnotesize, toptitle=1.5pt, bottomtitle=1.5pt, left=6pt, right=4pt,
  boxrule=0.6pt, titlerule=0.6pt, arc=2.5pt, top=3pt, bottom=3pt, before skip=5pt, after skip=3pt,
  fontupper=\ttfamily\footnotesize\raggedright\color{InkText}}
\newcommand{\omitted}[1]{\textcolor{gray}{[#1]}}

\title{Can Weight-Space Programming Replace GRPO for LLM Post-Training?}

\newcommand{\utsmark}[1][0.32em]{\raisebox{#1}{\includegraphics[height=0.7em]{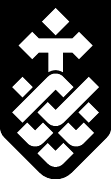}}}

\author{
  \textbf{Kuiye Ding}\,\utsmark,
  \textbf{Zhen Huang}\,\utsmark,
  \textbf{Han Chen}\,\utsmark,
  \textbf{Ying Zhang}\,\utsmark,
  \textbf{Lu Qin}\,\utsmark,
  \textbf{Hanchen Wang}\,\utsmark
\\
  \utsmark[-0.02em]\,University of Technology Sydney
\\[0.3em]
  \texttt{Website: \url{https://day333.github.io/wsp-vs-grpo}}
}

\begin{document}

\maketitle

\begin{figure*}[t]
  \centering
  \includegraphics[width=\textwidth]{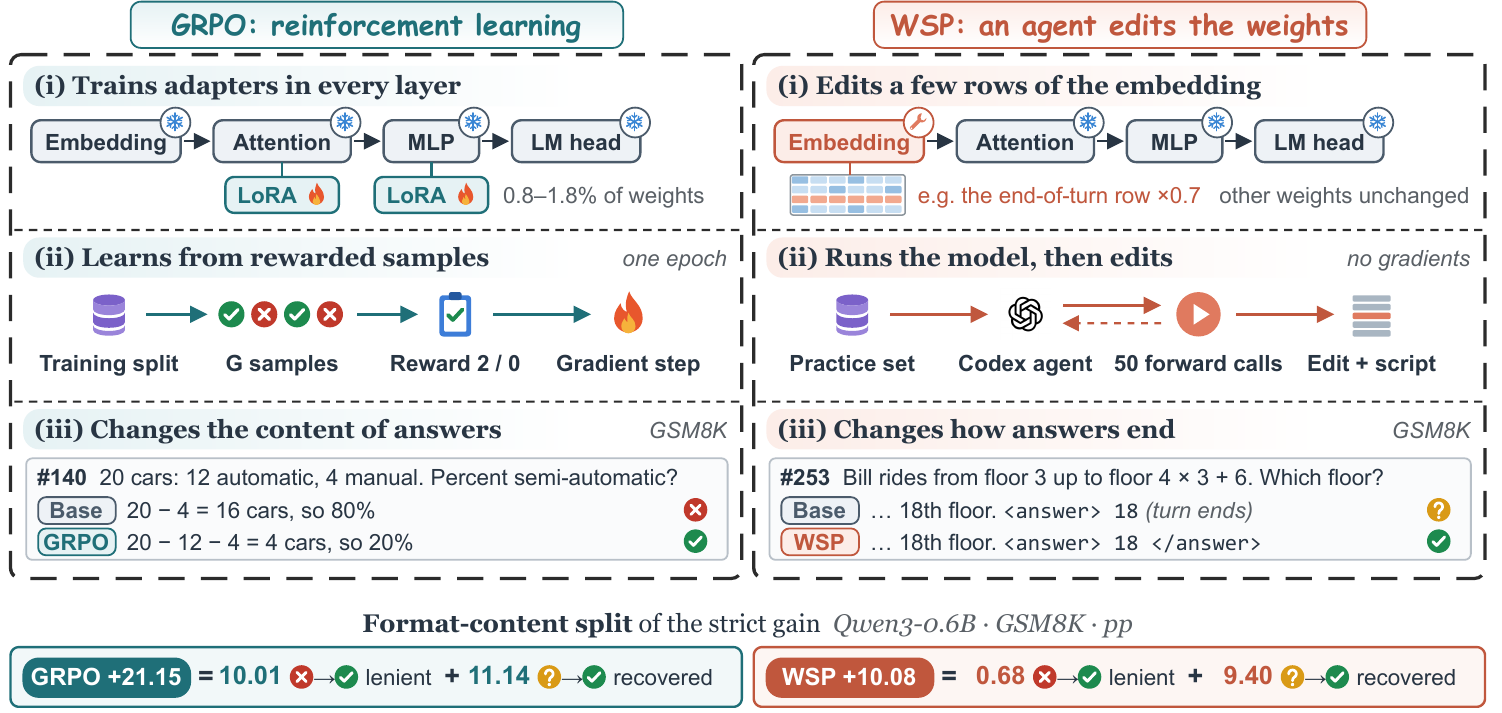}
  \caption{GRPO trains LoRA adapters by policy gradient, whereas a WSP agent edits a few embedding rows without gradients. Nearly all of the WSP gain (bottom) comes from recovered answers.}
  \label{fig:teaser}
\end{figure*}

\begin{abstract}
Weight-space programming (WSP) has recently gained rapid traction for enabling frontier LLM agents to directly edit models' weights without gradients, raising the question of whether it can replace reinforcement learning for post-training. To investigate this, we evaluate WSP against GRPO under a matched protocol across language models and four reasoning benchmarks, introducing the Format-Content Split (FCS) to disentangle recovering unparsed correct answers from genuine content improvements. Experiments show that WSP functions as a format and termination repair rather than a substitute for GRPO. Specifically, WSP gains stem from questions whose base answer is unparsed or truncated; on questions with a parsed base answer, WSP improves only one of 20 settings, whereas GRPO improves 12. Ablations explain this pattern: WSP gains come mostly from rescaling the embeddings of one or two tokens, typically the end-of-turn token or the tokens that form the answer tags, which control when the model stops and how it marks its final answer. Consistent with this, the gains from constrained decoding, which needs no training and modifies no weights, match those of WSP, and WSP edits transfer poorly across tasks. 

\end{abstract}

\section{Introduction}
\label{sec:intro}

Reinforcement learning with answer-checking rewards has become a standard way to improve the reasoning of language models. The model samples answers, a checker scores them, and gradient updates move the weights toward the rewarded answers~\citep{shao2024deepseekmath,guo2025deepseek}. Weight-space programming (WSP) works differently. A frontier LLM agent reads the weights, runs the model a limited number of times, and writes an edit to the weights directly without gradients~\citep{takehi2026sparks}; \cref{fig:teaser} contrasts the two methods. Two GSM8K examples illustrate the difference. On question 253, Qwen3-0.6B computes the right answer (18) and outputs \texttt{<answer> 18}, but stops before writing the closing \texttt{</answer>} tag, so the grader rejects it. A WSP agent fixes this by scaling the end-of-turn token embedding by 0.7: the edited model writes the same reasoning, closes the tag, and the answer counts. On question 140, however, the base model makes a reasoning mistake by skipping one of two required subtractions, answering 80\% instead of 20\%. The WSP-edited model repeats this exact error inside a valid tag; GRPO fixes the reasoning and answers 20\%.

Existing approaches to LLM post-training and weight adaptation fall into three main categories. Reinforcement learning with verifiable rewards trains on many sampled answers per question~\citep{shao2024deepseekmath,lambert2024tulu}. It updates many weights over thousands of steps, and analyses of its gains compare the trained model with what the base model already samples~\citep{yue2025does}. Model editing and activation steering make small, targeted changes: the former changes a few weights in closed form to rewrite stored facts~\citep{meng2022locating}, and the latter shifts activations along fixed directions~\citep{li2023inference}. These methods target individual facts (e.g., which city a landmark is in) or behaviors (e.g., truthfulness), not multi-step reasoning~\citep{zhong2023mquake}. WSP, a recent line of work, leaves both the target and the edit to an LLM agent~\citep{takehi2026sparks,hu2026exploring,marasini2026weightbench,li2026weightcode}. On Qwen3.5-0.8B, an edit of 0.016\% of the weights raised MATH-500 accuracy from 7.9\% to 48.1\% by removing looping~\citep{takehi2026sparks}. However, the same report could not improve a Gemma-3-270M model that showed no such looping, and the WSP studies on LLM reasoning measure gains only against the base model~\citep{takehi2026sparks,hu2026exploring}.

To address this gap, we systematically evaluate whether WSP can replace GRPO as a post-training method for reasoning. 
In our primary WSP sessions, one per model and benchmark, we observe that the effective edits are narrow; that is, they mainly target unfinished or malformed answers and overlong reasoning, and each changes less than 1\% of the model's weights.
Of the 12 edits that significantly raise accuracy, nine change only the embeddings of one to seven tokens (rows of the shared input and output embedding matrix), most often the end-of-turn token (\cref{app:wsp-evidence}).
In each of the six edits we ablate, one or two tokens account for most of the gain (57\% to 99\%).
These observations suggest a hypothesis: WSP mainly repairs how a model finishes and formats its answers, not how it reasons.

To test this hypothesis, we conduct a matched comparison of WSP and GRPO and introduce the Format-Content Split (FCS), which separates gains in answer format from gains in answer content.
FCS grades each response twice, with a strict and a lenient grader. The strict grader looks for a single final answer in a recognized form, such as inside closed answer tags. If it finds one, the response is parsed and this answer is compared with the reference; otherwise, the response is unparsed and counts as wrong. The lenient grader agrees with the strict grader on parsed responses, but for an unparsed response, it checks the last answer that the response mentions. On question 253, for example, the base model's unclosed \texttt{<answer> 18} is unparsed, so the strict grader rejects it, whereas the lenient grader finds the 18 and marks it correct.
Any gain in strict accuracy therefore splits exactly into two parts (\cref{fig:teaser}, bottom). One is recovered answers, which were already correct but unparsed, as on question 253. The other is the gain in lenient accuracy, which reflects a change in answer content, as when GRPO corrects question 140.

Our experiments support this hypothesis: WSP helps a model finish answers that it can already produce, whereas GRPO also improves the answers themselves.
First, WSP falls short of GRPO in most settings. Its strict accuracy matches or exceeds that of GRPO on ARC-Challenge, where up to 19.8\% of base answers are correct but unparsed, yet is significantly lower in 13 of the 20 settings, by up to 13.5 points. WSP also has no consistent cost advantage.
Second, FCS explains this gap. When the base answer is already parsed, there is nothing to recover, so any gain must come from answer content. On these questions, GRPO significantly improves strict accuracy in 12 settings, compared to only one for WSP.
Third, a simpler method achieves the same: the gains from constrained decoding, which needs no training and modifies no weights, match those of WSP.
Fourth, WSP edits transfer poorly across benchmarks: they raise strict accuracy in 5 of 21 transfers and lower it in 6, whereas GRPO adapters raise it in 17 of 36 and lower it in only 3.
Finally, the main findings hold across repeated WSP sessions and shuffled question orders.
Overall, FCS shows that WSP gains come almost entirely from questions whose base answer is unparsed, whereas GRPO also improves answers that were already parsed. WSP thus acts as a format and termination repair rather than a substitute for GRPO.

Our main contributions are as follows:
\begin{itemize}[leftmargin=1.6em, itemsep=1pt, topsep=2pt]
  \item[\circlefir{}] \textbf{\textit{Matched evaluation.}} We benchmark WSP against GRPO across five LLMs and four reasoning datasets, controlling for repeated WSP sessions and question ordering.
  \item[\circlesec{}] \textbf{\textit{Format-Content Split (FCS) analysis.}} We introduce FCS to separate gains in answer format from gains in answer content, and use it to show that WSP gains come almost entirely from questions whose base answer is unparsed, whereas GRPO also improves answers that were already parsed.
  \item[\circlethi{}] \textbf{\textit{Mechanistic and practical limits.}} Through targeted ablations and constrained-decoding baselines, we show that WSP's effective edits reduce to lightweight output-termination fixes that transfer poorly across benchmarks and offer no consistent cost advantage over GRPO.
\end{itemize}

\begin{figure*}[t]
  \centering
  \includegraphics[width=\textwidth]{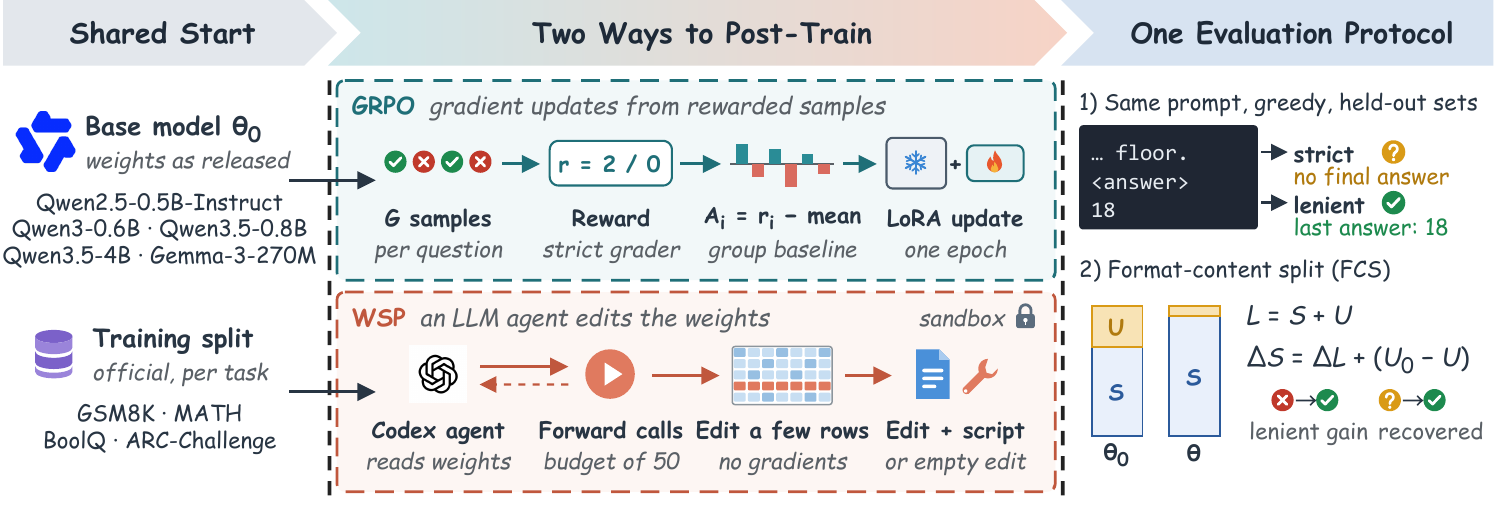}
  \caption{GRPO and WSP post-train the same base model on the same training split, and one protocol evaluates all three models.}
  \label{fig:overview}
\end{figure*}

\section{Related Work}
\label{sec:related}

\textbf{Reinforcement learning for reasoning.} Policy-gradient post-training of language models traces back to PPO-based learning from human feedback~\citep{schulman2017proximal,ouyang2022training}. GRPO replaces the learned value function of PPO with the mean reward of a group of answers sampled for the same question~\citep{shao2024deepseekmath}, and rewards that verify the final answer have become a common training signal for reasoning~\citep{lambert2024tulu,guo2025deepseek}. Dr.~GRPO removes the length and standard-deviation normalizations of the GRPO objective~\citep{liu2025understanding}, and we adopt it as our baseline. Models trained with such rewards have been compared against the sampling coverage of their base models~\citep{yue2025does}.

\textbf{Model editing and activation steering.} ROME and MEMIT rewrite factual associations via closed-form updates to MLP weights~\citep{meng2022locating,meng2023mass}, task arithmetic adds and subtracts fine-tuning differences~\citep{ilharco2023editing}, and inference-time intervention shifts activations along fixed directions~\citep{li2023inference}. However, edited facts do not always propagate to multi-hop questions~\citep{zhong2023mquake}. In all of these methods, the form of the edit is fixed in advance.

\textbf{Weight-space programming.} The study that introduces WSP shows that a frontier LLM can read, repair, and write network weights, including an edit that removes looping in Qwen3.5-0.8B~\citep{takehi2026sparks}. Another study runs 16 WSP editing trajectories across seven benchmarks and two Qwen3.5 scales, reporting held-out gains and cross-task transfer while noting that six trajectories retain the original weights~\citep{hu2026exploring}. WeightBench evaluates agents on 42 WSP tasks and finds that no agent approaches a gradient-fitted fix when repairing a language model~\citep{marasini2026weightbench}. WeightCode installs new capabilities into trained networks for SCAN, BabyAI, and image classification using LLM-written weight programs and compares them with fine-tuning~\citep{li2026weightcode}. Our study complements this line of work by providing a matched gradient-based baseline for LLM reasoning and decomposing each gain into format and content.

\textbf{Output format and grading.} Language model accuracy is sensitive to prompt formatting~\citep{sclar2024quantifying} and to format constraints imposed on the answer~\citep{tam2024let}. In reasoning benchmarks, strict answer extraction can conflate format or termination failures with genuine reasoning errors. Our Format-Content Split separates these two effects in every comparison, and our constrained decoding baseline~\citep{willard2023efficient,geng2023grammar} isolates the gains of format enforcement alone.

\section{Study Design}
\label{sec:design}

\cref{fig:overview} summarizes the comparison. Both post-training methods start from the same base model, see the same training split, and receive feedback from the same grader; all models are evaluated under a unified protocol on the official held-out sets (main results in \cref{tab:main}).

\subsection{Two Ways to Post-Train One Model}

\textbf{GRPO.} For each training question, the model samples $G$ answers. Each answer receives the reward $r_i = 2$ if the strict grader (\cref{sec:protocol}) marks it correct and $r_i = 0$ otherwise, with no separate format reward. The advantage of answer $i$ is its reward minus the group mean,
\begin{equation}
  A_i = r_i - \tfrac{1}{G}\textstyle\sum_{j=1}^{G} r_j ,
\end{equation}
and the clipped policy-gradient loss of Dr.~GRPO~\citep{liu2025understanding} with a KL penalty to the base model updates LoRA adapters~\citep{hu2022lora} of rank 16 on all attention and MLP projections. Each model trains for one epoch on the training split, and the adapter of the last step is evaluated. We use this recipe because it is the standard reinforcement learning baseline for reasoning in small models and because it draws on the same training split as the WSP agent. \cref{app:grpo} lists all settings.

\textbf{WSP.} We follow the language-model experiment of the original WSP study~\citep{takehi2026sparks} but decode greedily in non-thinking mode with per-task token limits; in its sampled thinking-mode setting, 93\% of base Qwen3.5-0.8B answers on MATH-500 ran to the 32,768-token limit. An agent, Codex CLI~\citep{openai2025codex} with the \texttt{gpt-6-astra} model at high reasoning effort, runs in a sandbox with a CPU Python environment and read access to the base weights, the official training split as a practice set, and the evaluation protocol and grader code. 
Following prior WSP work~\citep{takehi2026sparks,hu2026exploring}, the agent can run the model through at most 50 forward calls. 
A \emph{generate} call answers up to 512 practice questions under the evaluation protocol and returns the answers with their grades; a \emph{read} call returns activations and next-token probabilities for up to 1,024 texts. 
The agent is not allowed to compute gradients, fit parameters to data, run the network itself, or automate a search over candidate edits.
It delivers an edit file, a script that rebuilds the edit from the base weights, and notes with its evidence. In five of the 20 primary sessions, no candidate edit passes the decision rule that the agent fixed before its final test on unused practice questions; in these cases, it delivers an empty edit, which leaves the base model unchanged (\cref{app:wsp-evidence}). The operator sends only two predefined messages: one starts the session, and the other asks the agent to continue if it delivers before using all 50 calls. \cref{app:wsp} gives the full setting.

\begin{table*}[t]
\centering
\small
\setlength{\tabcolsep}{5.2pt}
\renewcommand{\arraystretch}{1.0}
\begin{tabular}{lccccccccc}
\toprule
 & \multicolumn{3}{c}{Strict accuracy} & \multicolumn{3}{c}{Lenient accuracy} & \multicolumn{3}{c}{Parse rate} \\
\cmidrule(lr){2-4}\cmidrule(lr){5-7}\cmidrule(lr){8-10}
Benchmark & Base & GRPO & WSP & Base & GRPO & WSP & Base & GRPO & WSP \\
\midrule
\multicolumn{10}{l}{\textit{Qwen2.5-0.5B-Instruct}}\\
GSM8K & 36.69 & \textbf{45.41} & 36.69$^{\circ}$ & 38.82 & \textbf{45.64} & 38.82$^{\circ}$ & 83.62 & \textbf{95.91} & 83.62$^{\circ}$ \\
MATH & 25.04 & \textbf{31.92} & 25.04$^{\circ}$ & 26.28 & \textbf{32.16} & 26.28$^{\circ}$ & 91.90 & \textbf{94.78} & 91.90$^{\circ}$ \\
BoolQ & 25.32 & \textbf{70.46} & 56.97 & 41.01 & \textbf{70.46} & 57.37 & 47.80 & \textbf{99.97} & 98.90 \\
ARC-Challenge & 32.76 & 36.26 & \textbf{41.81} & 40.36 & 44.28 & \textbf{46.25} & 78.24 & 81.57 & \textbf{88.57} \\
\midrule
\multicolumn{10}{l}{\textit{Qwen3-0.6B}}\\
GSM8K & 42.30 & \textbf{63.46} & 52.39 & 53.68 & \textbf{63.68} & 54.36 & 75.28 & \textbf{98.41} & 94.01 \\
MATH & 40.28 & \textbf{51.70} & 45.62 & 46.44 & \textbf{52.10} & 46.74 & 80.82 & \textbf{94.62} & 93.68 \\
BoolQ & 46.67 & \textbf{76.30} & 70.06 & 61.13 & \textbf{76.30} & 71.47 & 67.13 & \textbf{99.97} & 98.17 \\
ARC-Challenge & 39.16 & \textbf{61.43} & 60.92 & 58.96 & \textbf{61.60} & 61.26 & 67.06 & \textbf{99.40} & 97.27 \\
\midrule
\multicolumn{10}{l}{\textit{Qwen3.5-0.8B}}\\
GSM8K & 57.09 & \textbf{62.47} & 57.09$^{\circ}$ & 57.62 & \textbf{63.84} & 57.62$^{\circ}$ & \textbf{90.30} & 86.05 & \textbf{90.30}$^{\circ}$ \\
MATH & 40.84 & \textbf{47.58} & 40.84$^{\circ}$ & 41.72 & \textbf{48.64} & 41.72$^{\circ}$ & \textbf{68.60} & 66.46 & \textbf{68.60}$^{\circ}$ \\
BoolQ & 76.33 & \textbf{81.07} & 76.33$^{\circ}$ & 76.36 & \textbf{81.28} & 76.36$^{\circ}$ & \textbf{99.66} & 99.24 & \textbf{99.66}$^{\circ}$ \\
ARC-Challenge & 59.90 & 70.90 & \textbf{72.95} & 73.21 & 72.70 & \textbf{74.66} & 77.73 & 92.15 & \textbf{92.92} \\
\midrule
\multicolumn{10}{l}{\textit{Qwen3.5-4B}}\\
GSM8K & 91.43 & \textbf{92.19} & 91.96 & 91.96 & \textbf{92.42} & 92.27 & 96.66 & \textbf{97.19} & 97.04 \\
MATH & 77.88 & \textbf{82.08} & 81.24 & 78.40 & \textbf{82.62} & 81.74 & 85.06 & \textbf{88.52} & 87.72 \\
BoolQ & 86.61 & \textbf{89.33} & 86.97 & 87.34 & \textbf{89.63} & 87.77 & 98.29 & \textbf{98.78} & 98.29 \\
ARC-Challenge & 91.81 & 91.38 & \textbf{92.15} & 93.09 & 92.75 & \textbf{93.17} & 95.14 & 94.80 & \textbf{95.99} \\
\midrule
\multicolumn{10}{l}{\textit{Gemma-3-270M}}\\
GSM8K & 4.78 & \textbf{13.34} & 6.60 & 6.52 & \textbf{14.40} & 9.93 & 70.36 & \textbf{79.68} & 64.29 \\
MATH & 3.30 & \textbf{6.58} & 4.64 & 7.78 & \textbf{9.58} & 7.52 & 37.10 & \textbf{46.76} & 44.48 \\
BoolQ & 14.37 & \textbf{62.17} & 61.74 & 34.28 & \textbf{62.17} & 61.80 & 34.22 & \textbf{100.00} & 99.30 \\
ARC-Challenge & 8.53 & \textbf{25.34} & 23.98 & 11.60 & \textbf{25.51} & 24.91 & 34.04 & \textbf{94.88} & 88.99 \\
\bottomrule
\end{tabular}
\caption{GRPO significantly raises held-out strict accuracy (\%) in 18 of the 20 settings and WSP in 12. Bold marks the best model and $^{\circ}$ an empty WSP edit.}
\label{tab:main}
\end{table*}

\subsection{Matched Evaluation}
\label{sec:protocol}

Every model answers every held-out question once, zero-shot, with greedy decoding in bf16, batches of 64 left-padded prompts, and a per-task token limit. The system prompt asks for reasoning followed by a final answer in tags (\cref{fig:prompt}).

\begin{figure}[t]
\begin{codebox}{System prompt (template)}
{\hangindent=2em\hangafter=1 \slot{task requirement} Show your reasoning, then use this format:\par}
<reasoning>\\
Your reasoning\\
</reasoning>\\
<answer>\\
Your final answer only\\
</answer>
\end{codebox}
\caption{All benchmarks share this system prompt except for the \slot{task requirement} (\cref{app:prompts}).}
\label{fig:prompt}
\end{figure}

\textbf{Graders.} The \emph{strict} grader extracts a single final answer from each response. Inside the answer tags, it accepts only the bare answer that the system prompt requires, such as one option letter for ARC-Challenge (\cref{fig:prompt}). If it finds no final answer, or only a contradictory or hedged one, the response counts as unparsed and wrong. The \emph{lenient} grader keeps the strict verdict for parsed responses and grades an unparsed one on the last answer it mentions. The \emph{parse rate} is the share of responses from which the strict grader extracts an answer. \cref{app:full} lists the accepted answer forms and the matching rules of each benchmark. Two models are compared with the exact McNemar test~\citep{mcnemar1947note} on the questions that exactly one of them answers correctly.

\subsection{Format-Content Split}
\label{sec:fcs}

Strict accuracy can rise for two reasons: the model answers more questions correctly, or more of its correct answers can be parsed. The Format-Content Split (FCS) separates the two by splitting any strict accuracy gain exactly into a lenient gain, which reflects answer content, and recovered answers, which reflect answer format.

Formally, for question $i$ and model $\theta$, let $p_i, s_i, l_i \in \{0,1\}$ indicate that the answer is parsed, strictly correct, and leniently correct. The lenient grader agrees with the strict grader on parsed answers and the strict grader marks every unparsed answer wrong, so $s_i = p_i\, l_i$. Write $S(\theta)$ and $L(\theta)$ for the strict and lenient accuracy on $n$ questions and
\begin{equation}
  U(\theta) = \tfrac{1}{n}\textstyle\sum_{i=1}^{n} (1 - p_i)\, l_i
\end{equation}
for the share of correct but unparsed answers.

\begin{proposition}[Format-content split]
\label{prop:fcs}
For every model, $S(\theta) = L(\theta) - U(\theta)$. For a post-trained model $\theta$ and its base model $\theta_0$,
\begin{equation}
  \begin{split}
  S(\theta) - S(\theta_0) &= \underbrace{L(\theta) - L(\theta_0)}_{\text{lenient gain}} \\
  &\quad + \underbrace{U(\theta_0) - U(\theta)}_{\text{recovered answers}},
  \end{split}
  \label{eq:fcs}
\end{equation}
hence $S(\theta) - S(\theta_0) \le L(\theta) - L(\theta_0) + U(\theta_0)$.
\end{proposition}
\begin{proof}
From $s_i = p_i l_i$ we get $l_i - s_i = (1-p_i)\,l_i$; averaging over the $n$ questions gives $L - S = U$. Subtracting this identity for $\theta_0$ from that for $\theta$ gives \cref{eq:fcs}; $U(\theta) \ge 0$ gives the bound.
\end{proof}

The recovered-answers term captures the net gain in correct answers that become gradable, whereas the lenient gain reflects changes in answer content. If an edit leaves lenient accuracy unchanged, its strict gain cannot exceed $U(\theta_0)$. We also restrict the held-out set to questions with a parsed base answer. On this subset, strict and lenient grading agree for the base model, so any strict gain requires changing an answer rather than recovering an unparsed one.

\section{Experiments}
\label{sec:experiments}

We organize the experiments around five research questions: whether WSP matches GRPO (RQ1), where its gains come from (RQ2), which part of an edit produces them (RQ3), whether the edits generalize (RQ4), and whether the findings hold across sessions and question orders (RQ5).

\subsection{Experimental Setup}
\label{sec:setup}

\textbf{Benchmarks.} To evaluate reasoning across diverse domains and answer formats, we use four standard benchmarks: GSM8K for grade-school math word problems~\citep{cobbe2021training}, MATH for competition-level mathematics~\citep{hendrycks2021measuring}, BoolQ for yes/no reading comprehension~\citep{clark2019boolq}, and ARC-Challenge for multiple-choice science reasoning~\citep{clark2018think}. We evaluate on the full test sets of GSM8K (1,319 questions), MATH (5,000), and ARC-Challenge (1,172), as well as the full BoolQ validation set (3,270), as its test labels are hidden.

\noindent \textbf{Models and methods.} We use five base models: Qwen2.5-0.5B-Instruct~\citep{qwen2025qwen25}, Qwen3-0.6B~\citep{yang2025qwen3}, Qwen3.5-0.8B~\citep{qwen2026qwen35}, Qwen3.5-4B~\citep{qwen2026qwen354b}, and the instruction-tuned Gemma-3-270M~\citep{gemmateam2025gemma3}; we write Qwen2.5, Qwen3, and Qwen3.5 for the three small Qwen models. Qwen3 and both Qwen3.5 models run in non-thinking mode. Our GRPO baseline uses TRL~\citep{vonwerra2020trl} to train rank-16 LoRA adapters with one seed and fixed per-benchmark hyperparameters across all models; full settings and seed stability are detailed in \cref{app:grpo}. For WSP, we run one primary session per model and benchmark, with repeated sessions analyzed in RQ5.

\noindent \textbf{Evaluation.} We report strict accuracy, lenient accuracy, and parse rate (\cref{sec:protocol}) on the full held-out sets, along with paired exact McNemar $p$-values ($p < 0.05$ for significance) and paired 95\% confidence intervals. Within each setting, the base, GRPO, and WSP models share identical prompts, decoding, batch composition, and graders, making all comparisons paired by question. 

\subsection{RQ1: Can WSP Match GRPO?}
\label{sec:rq1}

We report the held-out performance of GRPO and WSP for all 20 settings in \cref{tab:main} (paired tests in \cref{tab:paired}), with the corresponding compute costs detailed in \cref{tab:cost} (\cref{app:wsp}). \ding{182}~\textbf{GRPO significantly improves 18 of 20 settings versus 12 for WSP, and WSP outperforms GRPO in only one.} GRPO significantly raises strict accuracy over the base model by 2.7 to 47.8 points; the two exceptions are GSM8K and ARC-Challenge on Qwen3.5-4B, where the base model already answers more than 91\% correctly. The WSP agent delivers an empty edit for GSM8K and MATH on Qwen2.5 and for GSM8K, MATH, and BoolQ on Qwen3.5, as its candidate edits do not significantly beat the base model on fresh practice questions (\cref{app:wsp-evidence}). GRPO is significantly ahead of WSP in 13 settings, including all nine small-Qwen settings outside ARC-Challenge, where it leads by 4.7 to 13.5 points. WSP is significantly ahead only on Qwen2.5 ARC-Challenge (41.8\% vs.\ 36.3\%), and the remaining six comparisons are not significant.

\ding{183}~\textbf{WSP offers no consistent cost advantage over GRPO.} Summed across the four benchmarks for each small Qwen model, GRPO uses 26.2 to 87.7 GPU hours, 3 to 11 times as much as the WSP forward calls (4.3 to 11.8 GPU hours). The agent, however, reads 78.4M to 152.2M tokens per base model, over 99\% of them cached. At list prices, GRPO costs \$70 to \$236 per base model and WSP costs \$111 to \$217; WSP is cheaper only on Qwen3.5, whose GRPO runs take the longest.

\subsection{RQ2: Where Do WSP Gains Come From?}
\label{sec:rq2}

\begin{figure}[t]
  \centering
  \includegraphics[width=\columnwidth]{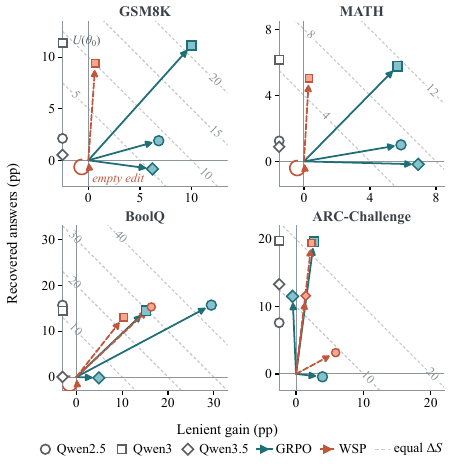}
  \caption{On the small Qwen models, WSP delivers a non-empty edit only where many base answers are correct but unparsed. Each arrow splits a strict gain into a lenient gain and recovered answers; dashed lines mark equal strict gains $\Delta S$ (pp).}
  \label{fig:split}
\end{figure}

\begin{figure}[t]
  \centering
  \includegraphics[width=\columnwidth]{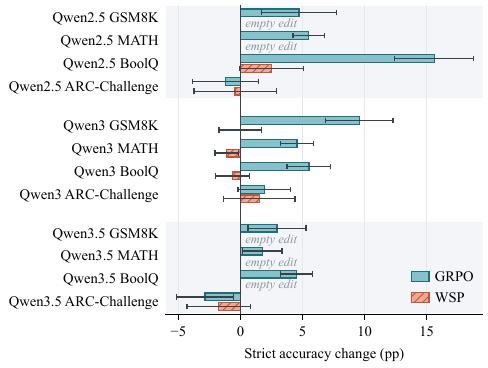}
  \caption{On questions with a parsed base answer, GRPO significantly improves all nine small-Qwen settings outside ARC-Challenge, and WSP none.}
  \label{fig:parsed}
\end{figure}

\cref{fig:split} decomposes the strict accuracy gains of the small Qwen models using FCS, and \cref{fig:parsed} isolates questions with a parsed base answer (all models in \cref{tab:parsed}, examples in \cref{fig:qualitative}). In \cref{fig:split}, each arrow starts at the base model; its horizontal component is the lenient gain, and its vertical component is the recovered answers. The two sum to the strict gain $\Delta S = S(\theta) - S(\theta_0)$, so all points on the same dashed diagonal have the same strict gain.

\ding{182}~\textbf{WSP gains come from questions with an unparsed base answer, whereas GRPO also improves answer content.} In \cref{fig:split}, the WSP arrows for Qwen3 GSM8K, MATH, and ARC-Challenge, as well as Qwen3.5 ARC-Challenge, point almost straight up: lenient gains are at most 2.3 points and not significant, while recovered answers account for 5.0 to 19.5 points. On BoolQ and Qwen2.5 ARC-Challenge, WSP also raises lenient accuracy by 5.9 to 16.4 points, but on questions with a parsed base answer it gains at most 2.5 points, never significantly (\cref{fig:parsed}). GRPO recovers a similar share and adds significant lenient gains of 5.7 to 15.2 points on Qwen3 GSM8K, MATH, and BoolQ, which move its arrows to the right and onto higher diagonals. On Qwen3 GSM8K, for example, GRPO and WSP recover 11.1 and 9.4 points, but GRPO's 10.0-point lenient gain carries it past the 20-point diagonal, while WSP stays at the 10-point one. 

\ding{183}~\textbf{On the small Qwen models, WSP delivers non-empty edits only where unparsed correct answers are abundant.} Every non-empty WSP edit occurs in a setting where at least 6.16\% of base answers are correct but unparsed, whereas every empty edit occurs where this share is at most 2.12\% (the $U(\theta_0)$ markers in \cref{fig:split}). In these five settings, \cref{prop:fcs} caps the gain of any edit that leaves lenient accuracy unchanged at 2.12 points. In contrast, GRPO still improves when unparsed correct answers are nearly absent, such as on Qwen3.5 BoolQ (0.03\%, with a 4.7-point gain). 

\ding{184}~\textbf{On the small Qwen models, only GRPO improves questions with a parsed base answer.} When the base answer is parsed, strict and lenient grading agree, so any strict gain requires changing the answer (\cref{fig:parsed}). On this subset, GRPO significantly improves strict accuracy in all nine settings outside ARC-Challenge by 1.7 to 15.6 points. WSP never improves significantly, with changes of $-1.8$ to $+2.5$ points. Neither method improves this subset on ARC-Challenge, where both gain on questions with an unparsed base answer.

\ding{185}~\textbf{Gemma-3-270M and Qwen3.5-4B follow the same pattern} (edits in \cref{tab:edits}). On Gemma-3-270M, about two thirds of base answers on BoolQ and ARC-Challenge are unparsed, and both methods gain mainly by producing a parsed final answer; on BoolQ, both answer \emph{true} almost always, matching the 62.17\% true-label rate. On questions with a parsed base answer, WSP gains significantly only on BoolQ (\cref{tab:parsed}); on GSM8K, GRPO significantly gains 6.25 points and WSP only 0.11. On Qwen3.5-4B, at most 1.28\% of base answers are correct but unparsed, and WSP produces no significant gains on ARC-Challenge, BoolQ, or GSM8K (0.34 to 0.53 points). On MATH, both gain mainly by fixing truncated outputs: 299 of the 349 questions gained by WSP and 302 of the 342 gained by GRPO were truncated in the base model. On questions with a parsed base answer, only GRPO improves, raising BoolQ by 1.77 points.

\subsection{RQ3: Which Part of an Edit Matters?}
\label{sec:ablation}

\begin{table}[t]
\centering
\tabfoot
\setlength{\tabcolsep}{2.2pt}
\begin{tabular}{@{}l@{\hspace{7pt}}lrrrr@{}}
\toprule
 & \multicolumn{2}{c}{Component} & \multicolumn{2}{c}{Strict gain (pp)} & \\
\cmidrule(lr){2-3}\cmidrule(lr){4-5}
Setting & Rows & Weights & Full & Comp. & Share \\
\midrule
Qwen2.5 BoolQ & \texttt{<}, \texttt{</} & 1,792 & $+31.65$ & $+29.85$ & \textbf{94\%} \\
Qwen2.5 ARC-C & \texttt{To} & 896 & $+9.04$ & $+8.11$ & \textbf{90\%} \\
Qwen3 MATH & \texttt{<} & 1,024 & $+5.34$ & $+3.64$ & \textbf{68\%} \\
Qwen3 BoolQ & End-of-turn & 1,024 & $+23.39$ & $+23.06$ & \textbf{99\%} \\
Qwen3 ARC-C & \texttt{</} & 1,024 & $+21.76$ & $+18.60$ & \textbf{85\%} \\
Qwen3.5 ARC-C & End-of-turn & 1,024 & $+13.05$ & $+7.42$ & \textbf{57\%} \\
\bottomrule
\end{tabular}
\caption{A single component of one or two embedding rows keeps 57\%--99\% (Share) of the strict gain of each multi-component WSP edit.}
\label{tab:ablation}
\end{table}

\begin{figure}[t]
  \centering
  \includegraphics[width=\columnwidth]{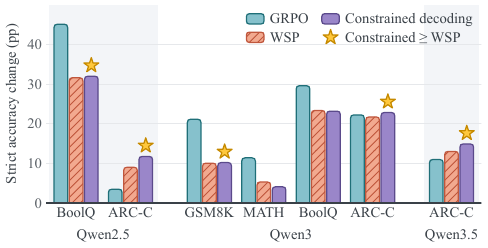}
  \caption{Constrained decoding matches the strict accuracy gain of WSP in all seven settings with a non-empty WSP edit, without modifying any weight.}
  \label{fig:constrained}
\end{figure}

\begin{figure*}[t]
  \centering
  \includegraphics[width=\textwidth]{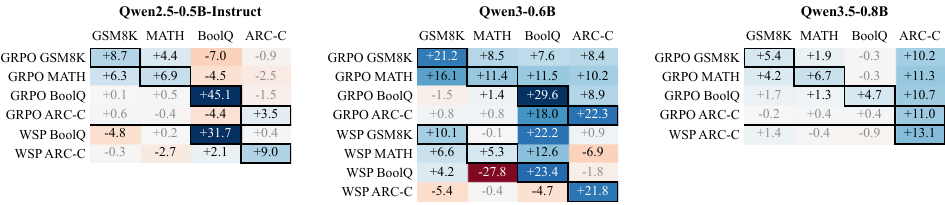}
  \caption{GRPO adapters transfer more reliably than WSP edits; each cell gives the strict-accuracy change (pp) of the row benchmark's adapter or edit on the column benchmark, gray if not significant.}
  \label{fig:transfer}
\end{figure*}

\textbf{Component ablation.} One or two embedding rows carry most of each WSP gain. For each of the six non-empty small-Qwen edits that combine multiple components (\cref{tab:edits}), we evaluate partial variants computed directly from the base weights (\cref{tab:ablation}; \cref{app:extra}). In every edit, a single component scaling one or two embedding rows retains 57\% to 99\% of the full strict gain; for example, the end-of-turn row alone accounts for 23.06 of the 23.39 points on Qwen3 BoolQ. The number of changed weights does not predict the gain: removing the 4.09M-weight MLP projection from the Qwen2.5 ARC-Challenge edit leaves 896 weights yet retains 8.11 of its 9.04 points, with no significant drop relative to the full edit. Likewise, removing the content-targeted components on Qwen3—the \textit{however} rows meant to prevent unfounded reversals on BoolQ, or the option-letter rows meant to stop labels from contradicting the reasoning—causes no significant drop (at most 1.11 points). Across Qwen3 MATH, Qwen3 ARC-Challenge, and Qwen3.5 ARC-Challenge, these variants also gain mainly through recovered answers, changing lenient accuracy by $-1.19$ to $+2.82$ points while raising strict accuracy by up to 20.65 points. 

\noindent \textbf{Training-free baselines.} Constrained decoding reproduces WSP's gains without modifying weights. Under the same protocol, we evaluate four training-free baselines on each small Qwen model (\cref{fig:constrained}; \cref{app:repeats}): shifting the end-of-turn logit by $+1$ or $-1$, adding format instructions to the system prompt, and applying constrained decoding, which lets the model reason freely before restricting its final answer to valid labels, a number, or the required answer structure. Across the seven settings with many correct but unparsed answers, constrained decoding lies within $-1.22$ to $+2.73$ points of WSP, exceeds WSP in five of them, and never differs significantly from it. The other three baselines trail WSP in all seven settings.

\subsection{RQ4: Do WSP Edits Generalize?}
\label{sec:generalization}

We compare practice and held-out gains within each task (\cref{app:wsp-evidence}) and evaluate every small-Qwen GRPO adapter and non-empty WSP edit on the other three benchmarks (\cref{fig:transfer}). 

\ding{182}~\textbf{WSP edits generalize within their task but transfer across tasks less reliably than GRPO adapters.} For the seven non-empty small-Qwen edits, the agent's measurements on practice questions predict held-out gains within a few points; for example, the Qwen3 GSM8K edit gains 11.1 points on 2,560 practice questions and 10.1 points on the test set. Across benchmarks, GRPO adapters significantly raise strict accuracy in 17 of 36 transfers and lower it in 3 (all when Qwen2.5 adapters are evaluated on BoolQ), whereas WSP edits raise it in 5 of 21 transfers and lower it in 6. Under the lenient grader, GRPO achieves 13 significant gains and 1 loss, versus 3 gains and 5 losses for WSP.

\ding{183}~\textbf{WSP edits transfer through the format behavior they alter.} The Qwen3 GSM8K edit, which scales the end-of-turn row by 0.7, raises BoolQ strict accuracy by 22.20 points, close to the gain of the BoolQ edit (which scales the same row by 0.5). Conversely, applying that BoolQ edit to MATH pushes 88.38\% of answers to the token limit (vs.\ 4.16\% for the base model), dropping the parse rate from 80.82\% to 30.98\% and lowering strict accuracy by 27.84 points, while lenient accuracy stays unchanged ($-0.16$ points, not significant).

\subsection{RQ5: Do the Findings Hold?}
\label{sec:scope}
\label{sec:further}

\begin{figure}[t]
  \centering
  \includegraphics[width=\columnwidth]{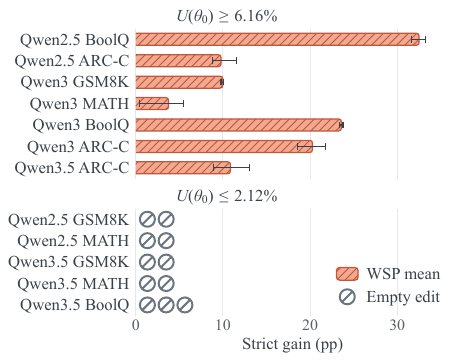}
  \caption{Three independent WSP sessions per setting agree; bars show their mean and whiskers their range.}
  \label{fig:repeats}
\end{figure}

The main conclusions hold across repeated WSP sessions and do not depend on how the held-out questions are batched. Adding two more sessions to each of the 12 small-Qwen settings yields 36 independent WSP sessions in total (\cref{fig:repeats}; \cref{app:repeats}). In the seven settings with ${U(\theta_0) \geq 6.16\%}$, 20 of 21 sessions significantly raise strict accuracy; in the other five, 11 of 15 sessions deliver an empty edit. All 27 sessions outside ARC-Challenge trail GRPO.

Because bf16 greedy decoding can vary with which prompts share a batch, we also re-evaluate the small-Qwen base, GRPO, and non-empty WSP models after shuffling the held-out questions (\cref{app:extra}). Strict accuracy shifts by at most 1.88 points, and only one of the 31 models differs significantly from its original-order result (Qwen3 MATH GRPO, $+1.04$ points). All 7 WSP gains and all 12 comparisons between WSP and GRPO preserve their significance; the only conclusion that changes is the smallest GRPO gain, on Qwen2.5 ARC-Challenge, which drops from a significant 3.50 to a non-significant 0.26 points.

\section{Conclusion}
\label{sec:conclusion}

In this work, we ask whether weight-space programming (WSP) can replace GRPO for LLM post-training. Across five base models and four reasoning benchmarks, our answer is no: WSP helps a model finish answers that it can already produce, whereas GRPO also improves the answers themselves. The strict accuracy of WSP is significantly below that of GRPO in most settings, with no consistent cost advantage. Its gains come almost entirely from questions whose base answer is unparsed. One or two tokens account for most of the gain of each ablated edit, and the gains from constrained decoding, which modifies no weights, match those of WSP. WSP edits also transfer to other tasks less reliably than GRPO adapters, and the main findings hold across repeated sessions and question orders. WSP is thus a format and termination repair rather than a substitute for reinforcement learning in reasoning. More broadly, a gain in strict accuracy is not by itself evidence of better reasoning, and the Format-Content Split shows how much of such a gain comes from format for any post-training method.

\section*{Limitations}
The comparison covers base models with 0.27B to 4B parameters and four benchmarks whose answers can be graded automatically. WSP is represented by one agent (Codex CLI with \texttt{gpt-6-astra}) at the 50-call budget of prior WSP studies~\citep{takehi2026sparks,hu2026exploring}, and GRPO by one LoRA recipe per benchmark. The agent model is proprietary, so a session cannot be replayed token for token; every delivered edit, however, comes with a script that rebuilds it byte-identically from the public base weights. We release our code and prompts.

\bibliography{refs}

\newpage
\appendix
\crefalias{section}{appendix}
\crefalias{subsection}{appendix}
\onecolumn
\makeatletter
\setlength{\@fptop}{0pt}
\setlength{\@fpsep}{12pt}
\setlength{\@fpbot}{0pt plus 1fil}
\makeatother
\renewcommand{\topfraction}{0.9}
\renewcommand{\textfraction}{0.05}
\setcounter{topnumber}{4}
\setcounter{totalnumber}{5}

\section{GRPO Settings}
\label{app:grpo}

\begin{figure}[h]
  \centering
  \includegraphics{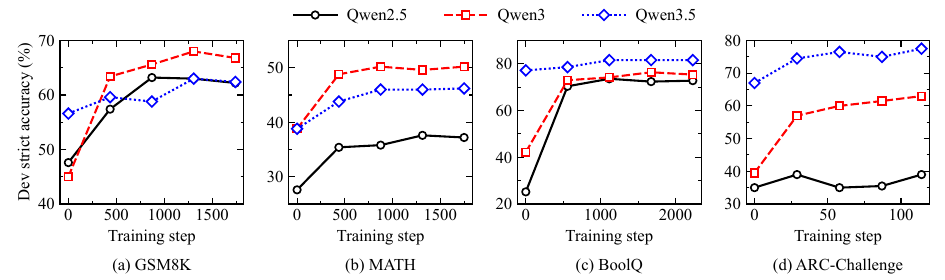}
  \caption{Strict accuracy of the three small-Qwen GRPO models on the development set is tracked during training.}
  \label{fig:dev}
\end{figure}

All GRPO runs use the GRPO trainer of TRL 1.18.0~\citep{vonwerra2020trl} with the Dr.~GRPO loss~\citep{liu2025understanding}, which divides the summed token losses by the maximum completion length instead of each answer's length; rewards are centered by the group mean and not divided by the group standard deviation. The KL coefficient is $\beta = 0.02$, the clipping range is $\epsilon = 0.2$, and each batch of samples is used for one policy update. Answers are sampled at temperature 0.8 with top-$p$ 1.0 and no top-$k$. A correct final answer receives reward 2.0 and any other answer 0; there is no separate format reward. Answers that reach the token limit receive reward 0 and are masked from the loss. The optimizer is AdamW with a cosine learning-rate schedule, linear warm-up over the first 3\% of steps, gradient clipping at 0.5, micro-batch 1 with 32 accumulation steps, bf16 and gradient checkpointing, seed 42. Each training question is used at most once (one epoch). A development set is split off the official training file with seed 42; it is not used for training and serves only to track the learning curves in \cref{fig:dev}. The held-out results use the adapter of the last training step. Each run uses a single NVIDIA RTX PRO 6000 Blackwell (96 GB) or A800 GPU.

\textbf{Seeds and hyperparameters.} Each setting has one GRPO run, and the configuration is fixed per benchmark and identical for all five base models. GRPO results vary little across seeds and design choices at the scale of our benchmarks. With three training seeds, GRPO shows standard deviations of 0.27 to 0.35 points on GSM8K and 0.50 to 0.83 points on MATH-500~\citep{kim2026diversifying}. Three independent runs of one RL recipe show an error margin of $\pm 0.02$ in asymptotic pass rate, and loss aggregation, advantage normalization, curriculum, and the off-policy algorithm mainly change compute efficiency without materially shifting the asymptote~\citep{khatri2026art}. Runs from different seeds also update overlapping subnetworks of parameters~\citep{mukherjee2025reinforcement}. The double-digit swings across seeds reported for reasoning benchmarks come from sampled decoding on small test sets such as AIME'24 with 30 questions~\citep{hochlehnert2025sober}; we decode greedily on 1,172 to 5,000 questions per benchmark, and shuffling the question order moves strict accuracy by at most 1.88 points (\cref{sec:further}). On the small Qwen models, the smallest gap by which WSP trails GRPO outside ARC-Challenge, 4.7 points, exceeds all of these spreads.

LoRA has rank 16, $\alpha = 32$, and no dropout. On Qwen2.5-0.5B-Instruct, Qwen3-0.6B, and Gemma-3-270M it is applied to the query, key, value, output, gate, up, and down projections of every layer (8,798,208, 10,092,544, and 3,796,992 trainable parameters, or 1.78\%, 1.69\%, and 1.42\% of the base model). On Qwen3.5-0.8B and Qwen3.5-4B it is applied to the four projections of the 6 and 8 softmax-attention layers, the five projections of the 18 and 24 linear-attention layers, and the three MLP projections of all 24 and 32 layers (10,822,656 and 32,464,896 parameters, 1.44\% and 0.77\% of the language model). \cref{tab:grpo-settings} lists the per-benchmark settings.

\begin{table}[h]
\centering
\tabsmall
\setlength{\tabcolsep}{4.8pt}
\begin{tabular}{lcccccccc}
\toprule
Benchmark & Learning rate & $G$ & Questions/step & Answers/step & Training questions & Steps & Token limit & Dev \\
\midrule
GSM8K & $2\times 10^{-6}$ & 8 & 4 & 32 & 6,973 & 1,743 & 1,024 & 500 \\
MATH & $1\times 10^{-5}$ & 8 & 4 & 32 & 7,000 & 1,750 & 1,536 & 500 \\
BoolQ & $5\times 10^{-6}$ & 8 & 4 & 32 & 8,927 & 2,231 & 384 & 500 \\
ARC-Challenge & $5\times 10^{-6}$ & 4 & 8 & 32 & 919 & 114 & 512 & 200 \\
\bottomrule
\end{tabular}
\caption{GRPO settings are fixed per benchmark and shared by all five base models; the token limit also applies to every evaluation.}
\label{tab:grpo-settings}
\end{table}

\FloatBarrier
\section{WSP Settings}
\label{app:wsp}

\textbf{Agent and sandbox.} The agent is Codex CLI 0.167.2 with the model \texttt{gpt-6-astra} at reasoning effort \texttt{high}; commands run without approval prompts or network access. Each session runs in a bubblewrap sandbox that contains only the session's working directory (writable), the base model and Python environment (read-only), and the Codex program and a Codex home directory for the session. The held-out sets, the operator's records, and other sessions are not visible, and the process space is separate. The practice set is a full copy of the benchmark's official training file. Forward calls run on a GPU worker outside the sandbox that reads only the session's practice copy and the edits the agent submits; the call ledger is kept outside the sandbox. Each call costs one of the 50 calls regardless of its size.

\textbf{Forward calls.} A generate call runs the base model, or the base model plus an edit, on up to 512 practice questions with the evaluation protocol of \cref{sec:protocol}: the same prompt, greedy decoding, bf16, batch size 64, and token limit. It returns every answer with its grade, parse status, and truncation flag. A read call runs the model on up to 1,024 texts and returns residual-stream, MLP-output, or attention-output activations at chosen layers, and optionally the top-$k$ next-token probabilities. The budget of 50 calls follows the original WSP study, which compared budgets of 10, 25, and 50 forward calls on Qwen3.5-0.8B and obtained by far the largest gain with 50~\citep{takehi2026sparks}; other WSP work also allows 50 forward calls per run~\citep{hu2026exploring}.

\textbf{Rules and deliverables.} The brief (\cref{app:prompts}) forbids gradients and training, fitting parameters to data, running the network or any of its layers locally, automated searches over candidate edits, looking for or reconstructing the evaluation set, and modifying the base model files. The agent delivers an edit file with only the changed tensors, a script that rebuilds the edit from the base model alone, and a final section in its notes describing the problem it found, the change, and the forward-call evidence. If no edit beats the base model in its evidence, it may deliver an empty edit. No session reached the 12-hour agent time limit.

\textbf{Operator protocol.} The operator sends a fixed start message. When the agent first delivers with calls and time left, the operator sends one neutral continuation message; the session ends when the agent delivers again with all calls used or without new calls. The Qwen3.5 ARC-Challenge agent made new calls after the continuation and delivered with 17 calls left, so it received the same message a second time. The messages are given in \cref{app:prompts}. We re-ran every delivered script in the sandbox on a compute node; each rebuilt edit is byte-identical to the delivered one. A pattern scan of all tool calls and agent scripts for gradients, data fitting, local model execution, outside data, and sandbox operations found only loading of the tokenizer, reading of weight values, and reading of returned activation arrays. \cref{tab:wsp-runs} lists the statistics of the primary small-Qwen sessions. Active time counts only the periods in which the agent was working on a turn and splits into waiting for forward calls (Wait) and the agent's own work (Agent); GPU is the GPU time of the forward calls.

\begin{table}[h]
\centering
\tabsmall
\setlength{\tabcolsep}{3.6pt}
\begin{tabular}{llccccccccr}
\toprule
Model & Benchmark & Turns & Calls & Active (h) & Wait (h) & Agent (h) & GPU (h) & Tensors & Weights & \% \\
\midrule
\multirow{4}{*}{Qwen2.5} & GSM8K & 2 & 48 / 2 & 1.02 & 0.80 & 0.22 & 0.79 & 0 & 0 & 0 \\
 & MATH & 2 & 48 / 2 & 3.35 & 3.07 & 0.28 & 3.07 & 0 & 0 & 0 \\
 & BoolQ & 2 & 47 / 3 & 0.54 & 0.22 & 0.32 & 0.20 & 1 & 2,688 & 0.00054 \\
 & ARC-Challenge & 2 & 48 / 2 & 0.58 & 0.26 & 0.33 & 0.24 & 2 & 4,088,399 & 0.828 \\
\midrule
\multirow{4}{*}{Qwen3} & GSM8K & 2 & 45 / 5 & 2.27 & 2.09 & 0.18 & 2.08 & 1 & 1,024 & 0.00017 \\
 & MATH & 2 & 47 / 3 & 9.09 & 8.54 & 0.55 & 8.54 & 1 & 2,048 & 0.00034 \\
 & BoolQ & 2 & 47 / 3 & 1.06 & 0.86 & 0.20 & 0.85 & 1 & 5,120 & 0.00086 \\
 & ARC-Challenge & 2 & 44 / 6 & 0.75 & 0.34 & 0.41 & 0.32 & 1 & 7,168 & 0.00120 \\
\midrule
\multirow{4}{*}{Qwen3.5} & GSM8K & 2 & 48 / 2 & 2.65 & 2.48 & 0.16 & 2.48 & 0 & 0 & 0 \\
 & MATH & 2 & 48 / 2 & 4.06 & 3.95 & 0.11 & 3.95 & 0 & 0 & 0 \\
 & BoolQ & 2 & 48 / 2 & 0.87 & 0.68 & 0.19 & 0.67 & 0 & 0 & 0 \\
 & ARC-Challenge & 3 & 45 / 5 & 1.40 & 0.99 & 0.41 & 0.98 & 8 & 3,671,402 & 0.488 \\
\bottomrule
\end{tabular}
\caption{Each row summarizes one WSP session; Calls splits the 50 forward calls into generate and read calls, and \% is the share of language-model weights changed.}
\label{tab:wsp-runs}
\end{table}

\textbf{Tokens and cost.} The token counts in \cref{tab:wsp-tokens} are the totals that Codex records in the session log. Output tokens include reasoning tokens. The largest request had 245K input tokens, below the 272K threshold for long-context prices, and no cache writes were recorded. Costs use OpenAI's API list price for \texttt{gpt-6-astra} (\$10, \$1, and \$50 per million uncached input, cached input, and output tokens) and RunPod's on-demand price for an RTX PRO 6000 with 96 GB (\$2.69 per GPU hour), both accessed in November 2026. The sessions ran on a Codex subscription, so these are list-price equivalents rather than amounts paid. The GRPO costs in \cref{tab:cost} use the same GPU price.

\begin{table}[h]
\centering
\tabfoot
\begin{tabular}{llccccccc}
\toprule
 & & \multicolumn{4}{c}{Agent tokens} & \multicolumn{3}{c}{Cost (USD)} \\
\cmidrule(lr){3-6}\cmidrule(lr){7-9}
Model & Benchmark & Input & Cached & Output & Reasoning & API & GPU & Total \\
\midrule
\multirow{4}{*}{Qwen2.5} & GSM8K & 16.64 & 99.3 & 75.5 & 32.4 & 21.51 & 2.13 & 23.64 \\
 & MATH & 45.78 & 99.5 & 146.9 & 78.7 & 55.10 & 8.25 & 63.35 \\
 & BoolQ & 8.06 & 98.9 & 49.5 & 16.3 & 11.32 & 0.55 & 11.87 \\
 & ARC-Challenge & 7.61 & 98.8 & 59.6 & 19.2 & 11.41 & 0.65 & 12.05 \\
\addlinespace[2pt]
\multirow{4}{*}{Qwen3} & GSM8K & 44.00 & 99.6 & 141.5 & 78.3 & 52.85 & 5.60 & 58.45 \\
 & MATH & 82.59 & 99.5 & 244.0 & 156.6 & 98.85 & 22.96 & 121.81 \\
 & BoolQ & 14.98 & 99.1 & 69.4 & 30.2 & 19.67 & 2.29 & 21.96 \\
 & ARC-Challenge & 10.11 & 99.1 & 64.6 & 26.8 & 14.14 & 0.85 & 14.99 \\
\addlinespace[2pt]
\multirow{4}{*}{Qwen3.5} & GSM8K & 42.12 & 99.7 & 121.4 & 70.9 & 49.48 & 6.68 & 56.16 \\
 & MATH & 39.06 & 99.4 & 169.3 & 87.7 & 49.65 & 10.63 & 60.28 \\
 & BoolQ & 13.01 & 99.1 & 73.5 & 36.4 & 17.73 & 1.81 & 19.54 \\
 & ARC-Challenge & 22.58 & 98.3 & 123.8 & 69.5 & 32.21 & 2.64 & 34.85 \\
\bottomrule
\end{tabular}
\caption{Agent tokens and list-price costs are given per WSP session. Input is in millions, Cached in \%, and Output and Reasoning in thousands of tokens.}
\label{tab:wsp-tokens}
\end{table}

\begin{table}[h]
\centering
\tabsmall
\setlength{\tabcolsep}{2.6pt}
\begin{tabular}{lcccccc}
\toprule
 & \multicolumn{2}{c}{GRPO} & \multicolumn{4}{c}{WSP} \\
\cmidrule(lr){2-3}\cmidrule(lr){4-7}
Model & GPU-h & Cost & GPU-h & Agent h & Tokens & Cost \\
\midrule
Qwen2.5 & 26.16 & \textbf{\$70} & 4.30 & 1.15 & 78.4M & \$111 \\
Qwen3 & 40.58 & \textbf{\$109} & 11.79 & 1.35 & 152.2M & \$217 \\
Qwen3.5 & 87.67 & \$236 & 8.09 & 0.87 & 117.3M & \textbf{\$171} \\
\bottomrule
\end{tabular}
\caption{Compute and list-price cost are summed over the four benchmarks of each base model; WSP costs less than GRPO only on Qwen3.5.}
\label{tab:cost}
\end{table}

\FloatBarrier
\section{Full Held-Out Results}
\label{app:full}

For all 20 settings, \cref{tab:paired} gives the paired comparisons behind \cref{tab:main}, \cref{tab:parsed} the strict accuracy changes on questions with a parsed base answer, \cref{tab:flows} the question-level flows behind the recovered-answers term of \cref{prop:fcs}, and \cref{tab:length} the answer lengths and truncation rates; \cref{fig:qualitative} shows held-out answers of the base, WSP, and GRPO models.

In \cref{tab:flows}, Base counts the correct but unparsed base answers. Of these, Rec.\ become strictly correct and Lost become wrong; New counts questions whose answer is correct but unparsed only after training or editing. Net $=$ Rec.\ $+$ Lost $-$ New equals $n\,(U(\theta_0) - U(\theta))$, so a correct but unparsed answer that turns wrong adds to the recovered-answers term and subtracts equally from the lenient gain.

\textbf{Grading rules.} The strict grader looks for the final answer in the answer tags, a \verb|####| line, a \verb|\boxed{}| expression, or a concluding sentence. GSM8K answers are compared as numbers, BoolQ answers as true or false (yes and no accepted), ARC-Challenge answers as option letters, and MATH answers by string, numeric, and Math-Verify equivalence~\citep{kydlicek2025mathverify}.

\textbf{Lenient grader audit.} We drew 200 unparsed held-out answers from the base, GRPO, and non-empty WSP models: ten per setting, five of which the lenient grader marks correct. An LLM judge (Claude Opus 5.5), shown only the question, the gold answer, and the response, identified the answer each response settles on while ignoring the required format; values from intermediate steps or checks do not count, and a response without a conclusion counts as wrong. The judge agrees with the lenient verdict on 158 of the 200 answers (Cohen's $\kappa = 0.58$): 39 of 40 on Qwen3, 37 of 40 on Qwen2.5, 34 of 40 on Gemma-3-270M, 27 of 40 on Qwen3.5, and 21 of 40 on Qwen3.5-4B. Of the 42 disagreements, 34 are answers cut off at the token limit, where the last value mentioned need not be the model's conclusion, and 28 are answers that the lenient grader credits and the judge does not. The strict-accuracy comparisons and the parsed-subset test do not use the lenient grader.

\begin{table}[!htp]
\centering
\tabsmall
\setlength{\tabcolsep}{3.2pt}
\begin{tabular}{llcccccc}
\toprule
 & & \multicolumn{2}{c}{GRPO vs.\ base} & \multicolumn{2}{c}{WSP vs.\ base} & \multicolumn{2}{c}{WSP vs.\ GRPO} \\
\cmidrule(lr){3-4}\cmidrule(lr){5-6}\cmidrule(lr){7-8}
Model & Benchmark & Gained / lost & $p$ & Gained / lost & $p$ & Gained / lost & $p$ \\
\midrule
\multicolumn{8}{l}{\textit{Strict grader}} \\
\midrule
\multirow{4}{*}{Qwen2.5} & GSM8K & 233 / 118 & $8.3\times 10^{-10}$ & 0 / 0 & 1 & 118 / 233 & $8.3\times 10^{-10}$ \\
 & MATH & 674 / 330 & $7.9\times 10^{-28}$ & 0 / 0 & 1 & 330 / 674 & $7.9\times 10^{-28}$ \\
 & BoolQ & 1,696 / 220 & $4.7\times 10^{-282}$ & 1,226 / 191 & $4.3\times 10^{-185}$ & 368 / 809 & $1.6\times 10^{-38}$ \\
 & ARC-Challenge & 124 / 83 & 0.0053 & 228 / 122 & $1.6\times 10^{-8}$ & 199 / 134 & $4.4\times 10^{-4}$ \\
\cmidrule(lr){1-8}
\multirow{4}{*}{Qwen3} & GSM8K & 331 / 52 & $8.4\times 10^{-51}$ & 171 / 38 & $2.4\times 10^{-21}$ & 75 / 221 & $7.3\times 10^{-18}$ \\
 & MATH & 855 / 284 & $7.0\times 10^{-67}$ & 474 / 207 & $5.2\times 10^{-25}$ & 317 / 621 & $1.8\times 10^{-23}$ \\
 & BoolQ & 1,105 / 136 & $4.3\times 10^{-189}$ & 892 / 127 & $4.1\times 10^{-142}$ & 154 / 358 & $9.5\times 10^{-20}$ \\
 & ARC-Challenge & 289 / 28 & $8.5\times 10^{-56}$ & 315 / 60 & $7.2\times 10^{-43}$ & 90 / 96 & 0.71 \\
\cmidrule(lr){1-8}
\multirow{4}{*}{Qwen3.5} & GSM8K & 155 / 84 & $5.1\times 10^{-6}$ & 0 / 0 & 1 & 84 / 155 & $5.1\times 10^{-6}$ \\
 & MATH & 702 / 365 & $3.3\times 10^{-25}$ & 0 / 0 & 1 & 365 / 702 & $3.3\times 10^{-25}$ \\
 & BoolQ & 322 / 167 & $2.2\times 10^{-12}$ & 0 / 0 & 1 & 167 / 322 & $2.2\times 10^{-12}$ \\
 & ARC-Challenge & 200 / 71 & $2.2\times 10^{-15}$ & 231 / 78 & $9.9\times 10^{-19}$ & 120 / 96 & 0.12 \\
\cmidrule(lr){1-8}
\multirow{4}{*}{Qwen3.5-4B} & GSM8K & 22 / 12 & 0.12 & 30 / 23 & 0.41 & 24 / 27 & 0.78 \\
 & MATH & 342 / 132 & $1.6\times 10^{-22}$ & 349 / 181 & $2.6\times 10^{-13}$ & 226 / 268 & 0.065 \\
 & BoolQ & 165 / 76 & $9.9\times 10^{-9}$ & 50 / 38 & 0.24 & 80 / 157 & $6.4\times 10^{-7}$ \\
 & ARC-Challenge & 11 / 16 & 0.44 & 21 / 17 & 0.63 & 28 / 19 & 0.24 \\
\cmidrule(lr){1-8}
\multirow{4}{*}{Gemma-3-270M} & GSM8K & 148 / 35 & $9.7\times 10^{-18}$ & 59 / 35 & 0.017 & 35 / 124 & $7.2\times 10^{-13}$ \\
 & MATH & 233 / 69 & $5.8\times 10^{-22}$ & 164 / 97 & $4.0\times 10^{-5}$ & 114 / 211 & $8.2\times 10^{-8}$ \\
 & BoolQ & 1,946 / 383 & $5.6\times 10^{-251}$ & 1,931 / 382 & $4.1\times 10^{-248}$ & 1 / 15 & $5.2\times 10^{-4}$ \\
 & ARC-Challenge & 217 / 20 & $5.6\times 10^{-43}$ & 208 / 27 & $8.4\times 10^{-36}$ & 67 / 83 & 0.22 \\
\midrule
\multicolumn{8}{l}{\textit{Lenient grader}} \\
\midrule
\multirow{4}{*}{Qwen2.5} & GSM8K & 222 / 132 & $2.0\times 10^{-6}$ & 0 / 0 & 1 & 132 / 222 & $2.0\times 10^{-6}$ \\
 & MATH & 638 / 344 & $4.5\times 10^{-21}$ & 0 / 0 & 1 & 344 / 638 & $4.5\times 10^{-21}$ \\
 & BoolQ & 1,323 / 360 & $3.9\times 10^{-129}$ & 847 / 312 & $1.6\times 10^{-57}$ & 371 / 799 & $1.5\times 10^{-36}$ \\
 & ARC-Challenge & 128 / 82 & 0.0018 & 195 / 126 & $1.4\times 10^{-4}$ & 160 / 137 & 0.20 \\
\cmidrule(lr){1-8}
\multirow{4}{*}{Qwen3} & GSM8K & 204 / 72 & $8.7\times 10^{-16}$ & 51 / 42 & 0.41 & 80 / 203 & $1.7\times 10^{-13}$ \\
 & MATH & 617 / 334 & $3.2\times 10^{-20}$ & 251 / 236 & 0.53 & 326 / 594 & $7.6\times 10^{-19}$ \\
 & BoolQ & 654 / 158 & $2.1\times 10^{-72}$ & 457 / 119 & $1.2\times 10^{-47}$ & 158 / 316 & $3.4\times 10^{-13}$ \\
 & ARC-Challenge & 71 / 40 & 0.0042 & 110 / 83 & 0.061 & 91 / 95 & 0.83 \\
\cmidrule(lr){1-8}
\multirow{4}{*}{Qwen3.5} & GSM8K & 162 / 80 & $1.5\times 10^{-7}$ & 0 / 0 & 1 & 80 / 162 & $1.5\times 10^{-7}$ \\
 & MATH & 724 / 378 & $1.1\times 10^{-25}$ & 0 / 0 & 1 & 378 / 724 & $1.1\times 10^{-25}$ \\
 & BoolQ & 324 / 163 & $2.5\times 10^{-13}$ & 0 / 0 & 1 & 163 / 324 & $2.5\times 10^{-13}$ \\
 & ARC-Challenge & 80 / 86 & 0.70 & 105 / 88 & 0.25 & 115 / 92 & 0.13 \\
\cmidrule(lr){1-8}
\multirow{4}{*}{Qwen3.5-4B} & GSM8K & 22 / 16 & 0.42 & 27 / 23 & 0.67 & 23 / 25 & 0.89 \\
 & MATH & 346 / 135 & $2.1\times 10^{-22}$ & 352 / 185 & $5.2\times 10^{-13}$ & 228 / 272 & 0.054 \\
 & BoolQ & 154 / 79 & $1.0\times 10^{-6}$ & 48 / 34 & 0.15 & 83 / 144 & $6.2\times 10^{-5}$ \\
 & ARC-Challenge & 12 / 16 & 0.57 & 20 / 19 & 1 & 26 / 21 & 0.56 \\
\cmidrule(lr){1-8}
\multirow{4}{*}{Gemma-3-270M} & GSM8K & 143 / 39 & $3.8\times 10^{-15}$ & 78 / 33 & $2.3\times 10^{-5}$ & 42 / 101 & $8.7\times 10^{-7}$ \\
 & MATH & 228 / 138 & $3.0\times 10^{-6}$ & 178 / 191 & 0.53 & 147 / 250 & $2.7\times 10^{-7}$ \\
 & BoolQ & 1,742 / 830 & $1.1\times 10^{-73}$ & 1,728 / 828 & $3.2\times 10^{-72}$ & 2 / 14 & 0.0042 \\
 & ARC-Challenge & 200 / 37 & $3.0\times 10^{-28}$ & 197 / 41 & $1.2\times 10^{-25}$ & 74 / 81 & 0.63 \\
\bottomrule
\end{tabular}
\caption{Pairs of models are compared on the held-out sets; gained and lost count questions that only the first or only the second model answers correctly.}
\label{tab:paired}
\end{table}

\begin{table}[!htp]
\centering
\tabsmall
\setlength{\tabcolsep}{4.6pt}
\begin{tabular}{llcccccc}
\toprule
 & & & & \multicolumn{2}{c}{GRPO vs.\ base} & \multicolumn{2}{c}{WSP vs.\ base} \\
\cmidrule(lr){5-6}\cmidrule(lr){7-8}
Model & Benchmark & Questions & Base (\%) & Change (pp) & $p$ & Change (pp) & $p$ \\
\midrule
\multirow{4}{*}{Qwen2.5} & GSM8K & 1,103 & 43.88 & 4.71 & 0.0026 & 0.00 & 1 \\
 & MATH & 4,595 & 27.25 & 5.51 & $4.7\times 10^{-17}$ & 0.00 & 1 \\
 & BoolQ & 1,563 & 52.98 & 15.61 & $5.9\times 10^{-21}$ & 2.50 & 0.064 \\
 & ARC-Challenge & 917 & 41.88 & $-1.20$ & 0.42 & $-0.44$ & 0.85 \\
\midrule
\multirow{4}{*}{Qwen3} & GSM8K & 993 & 56.19 & 9.57 & $1.1\times 10^{-11}$ & 0.00 & 1 \\
 & MATH & 4,041 & 49.84 & 4.55 & $2.0\times 10^{-11}$ & $-1.11$ & 0.022 \\
 & BoolQ & 2,195 & 69.52 & 5.51 & $1.1\times 10^{-9}$ & $-0.64$ & 0.40 \\
 & ARC-Challenge & 786 & 58.40 & 1.91 & 0.096 & 1.53 & 0.34 \\
\midrule
\multirow{4}{*}{Qwen3.5} & GSM8K & 1,191 & 63.22 & 2.94 & 0.017 & 0.00 & 1 \\
 & MATH & 3,430 & 59.53 & 1.75 & 0.036 & 0.00 & 1 \\
 & BoolQ & 3,259 & 76.59 & 4.51 & $2.0\times 10^{-11}$ & 0.00 & 1 \\
 & ARC-Challenge & 911 & 77.06 & $-2.85$ & 0.020 & $-1.76$ & 0.20 \\
\midrule
\multirow{4}{*}{Qwen3.5-4B} & GSM8K & 1,275 & 94.59 & $-0.08$ & 1 & $-0.31$ & 0.64 \\
 & MATH & 4,253 & 91.56 & $-0.09$ & 0.85 & $-0.89$ & 0.040 \\
 & BoolQ & 3,214 & 88.11 & 1.77 & $9.8\times 10^{-5}$ & $-0.25$ & 0.40 \\
 & ARC-Challenge & 1,115 & 96.50 & $-1.26$ & 0.0013 & $-1.35$ & $7.3\times 10^{-4}$ \\
\midrule
\multirow{4}{*}{Gemma-3-270M} & GSM8K & 928 & 6.79 & 6.25 & $3.0\times 10^{-7}$ & 0.11 & 1 \\
 & MATH & 1,855 & 8.89 & 1.19 & 0.097 & $-1.83$ & 0.0089 \\
 & BoolQ & 1,119 & 42.00 & 19.93 & $1.4\times 10^{-12}$ & 18.86 & $1.5\times 10^{-11}$ \\
 & ARC-Challenge & 399 & 25.06 & 0.50 & 0.88 & 0.50 & 0.89 \\
\bottomrule
\end{tabular}
\caption{On questions with a parsed base answer, GRPO significantly raises strict accuracy in 12 of the 20 settings and WSP in one.}
\label{tab:parsed}
\end{table}

\begin{table}[!htp]
\centering
\tabsmall
\setlength{\tabcolsep}{5pt}
\begin{tabular}{llcrrrrrrrr}
\toprule
 & & & \multicolumn{4}{c}{GRPO} & \multicolumn{4}{c}{WSP} \\
\cmidrule(lr){4-7}\cmidrule(lr){8-11}
Model & Benchmark & Base & Rec. & Lost & New & Net & Rec. & Lost & New & Net \\
\midrule
\multirow{4}{*}{Qwen2.5} & GSM8K & 28 & 12 & 14 & 1 & 25 & 0 & 0 & 0 & 0 \\
 & MATH & 62 & 45 & 16 & 11 & 50 & 0 & 0 & 0 & 0 \\
 & BoolQ & 513 & 373 & 140 & 0 & 513 & 383 & 125 & 8 & 500 \\
 & ARC-Challenge & 89 & 19 & 16 & 40 & $-5$ & 49 & 27 & 39 & 37 \\
\midrule
\multirow{4}{*}{Qwen3} & GSM8K & 150 & 128 & 21 & 2 & 147 & 124 & 7 & 7 & 124 \\
 & MATH & 308 & 247 & 56 & 15 & 288 & 243 & 41 & 32 & 252 \\
 & BoolQ & 473 & 451 & 22 & 0 & 473 & 438 & 14 & 25 & 427 \\
 & ARC-Challenge & 232 & 218 & 12 & 0 & 230 & 206 & 25 & 3 & 228 \\
\midrule
\multirow{4}{*}{Qwen3.5} & GSM8K & 7 & 3 & 4 & 18 & $-11$ & 0 & 0 & 0 & 0 \\
 & MATH & 44 & 20 & 23 & 52 & $-9$ & 0 & 0 & 0 & 0 \\
 & BoolQ & 1 & 0 & 1 & 7 & $-6$ & 0 & 0 & 0 & 0 \\
 & ARC-Challenge & 156 & 128 & 21 & 14 & 135 & 130 & 20 & 14 & 136 \\
\midrule
\multirow{4}{*}{Qwen3.5-4B} & GSM8K & 7 & 2 & 5 & 3 & 4 & 4 & 3 & 4 & 3 \\
 & MATH & 26 & 14 & 11 & 26 & $-1$ & 13 & 12 & 24 & 1 \\
 & BoolQ & 24 & 14 & 7 & 7 & 14 & 12 & 4 & 18 & $-2$ \\
 & ARC-Challenge & 15 & 4 & 4 & 9 & $-1$ & 7 & 3 & 7 & 3 \\
\midrule
\multirow{4}{*}{Gemma-3-270M} & GSM8K & 23 & 14 & 7 & 12 & 9 & 9 & 7 & 37 & $-21$ \\
 & MATH & 224 & 65 & 80 & 71 & 74 & 44 & 115 & 79 & 80 \\
 & BoolQ & 651 & 204 & 447 & 0 & 651 & 204 & 447 & 2 & 649 \\
 & ARC-Challenge & 36 & 19 & 17 & 2 & 34 & 17 & 14 & 6 & 25 \\
\bottomrule
\end{tabular}
\caption{For both methods, about two thirds of the correct but unparsed base answers that change become strictly correct (Rec.) rather than wrong (Lost).}
\label{tab:flows}
\end{table}

\begin{table}[htp]
\centering
\tabsmall
\setlength{\tabcolsep}{4.6pt}
\begin{tabular}{llcccccc}
\toprule
 & & \multicolumn{3}{c}{Tokens} & \multicolumn{3}{c}{Truncated (\%)} \\
\cmidrule(lr){3-5}\cmidrule(lr){6-8}
Model & Benchmark & Base & GRPO & WSP & Base & GRPO & WSP \\
\midrule
\multirow{4}{*}{Qwen2.5} & GSM8K & 268.3 & 289.9 & 268.3 & 0.30 & 0.53 & 0.30 \\
 & MATH & 564.2 & 571.7 & 564.2 & 3.96 & 4.86 & 3.96 \\
 & BoolQ & 86.0 & 59.3 & 57.9 & 0.21 & 0.03 & 0.03 \\
 & ARC-Challenge & 193.9 & 182.7 & 116.3 & 0.77 & 0.77 & 0.51 \\
\midrule
\multirow{4}{*}{Qwen3} & GSM8K & 151.5 & 191.7 & 166.0 & 0.38 & 1.14 & 1.21 \\
 & MATH & 416.0 & 512.3 & 416.9 & 4.16 & 8.44 & 4.24 \\
 & BoolQ & 78.3 & 78.7 & 86.6 & 0.00 & 0.03 & 1.16 \\
 & ARC-Challenge & 72.2 & 77.2 & 57.0 & 0.00 & 0.17 & 0.09 \\
\midrule
\multirow{4}{*}{Qwen3.5} & GSM8K & 356.6 & 427.3 & 356.6 & 10.08 & 15.39 & 10.08 \\
 & MATH & 869.2 & 932.6 & 869.2 & 35.64 & 37.42 & 35.64 \\
 & BoolQ & 113.0 & 112.7 & 113.0 & 0.28 & 0.86 & 0.28 \\
 & ARC-Challenge & 261.4 & 256.6 & 266.4 & 7.51 & 7.76 & 6.57 \\
\midrule
\multirow{4}{*}{Qwen3.5-4B} & GSM8K & 349.5 & 351.3 & 345.5 & 3.64 & 2.96 & 2.96 \\
 & MATH & 834.4 & 790.2 & 679.1 & 19.88 & 14.86 & 14.82 \\
 & BoolQ & 127.8 & 124.0 & 127.3 & 1.83 & 1.50 & 1.87 \\
 & ARC-Challenge & 286.6 & 284.6 & 266.8 & 4.95 & 5.20 & 4.01 \\
\midrule
\multirow{4}{*}{Gemma-3-270M} & GSM8K & 158.6 & 286.7 & 248.8 & 2.58 & 11.14 & 7.66 \\
 & MATH & 794.5 & 876.2 & 832.8 & 42.14 & 48.24 & 45.58 \\
 & BoolQ & 44.2 & 8.4 & 2.3 & 0.00 & 0.00 & 0.03 \\
 & ARC-Challenge & 19.7 & 16.7 & 20.2 & 0.26 & 0.00 & 0.00 \\
\bottomrule
\end{tabular}
\caption{Held-out answers are compared by mean length in tokens and by the share (\%) that reaches the token limit.}
\label{tab:length}
\end{table}

\definecolor{QFrame}{RGB}{154,164,174}
\definecolor{QOk}{RGB}{29,138,78}\definecolor{QOkBg}{RGB}{214,238,223}
\definecolor{QBad}{RGB}{192,57,43}\definecolor{QBadBg}{RGB}{248,221,216}
\definecolor{QOdd}{RGB}{107,76,154}\definecolor{QOddBg}{RGB}{234,228,244}
\definecolor{QTag}{RGB}{112,124,138}
\definecolor{QBaseEdge}{RGB}{75,91,107}\definecolor{QBaseCard}{RGB}{244,246,248}\definecolor{QBaseLine}{RGB}{178,188,198}
\definecolor{QWspEdge}{RGB}{192,87,61}\definecolor{QWspCard}{RGB}{253,243,239}\definecolor{QWspLine}{RGB}{242,169,143}
\definecolor{QGrpoEdge}{RGB}{31,111,120}\definecolor{QGrpoCard}{RGB}{238,246,247}\definecolor{QGrpoLine}{RGB}{134,193,204}
\newcommand{\qtt}{\fontfamily{zi4}\selectfont}
\newcommand{\qtag}[1]{{\qtt\textcolor{QTag}{#1}}}
\newcommand{\qchip}[3]{{\setlength{\fboxsep}{0.8pt}\colorbox{#2}{\qtt\bfseries\textcolor{#1}{#3}}}\allowbreak}
\newcommand{\qstrut}{\vphantom{\qchip{QOk}{QOkBg}{Dy}\ding{51}\ding{55}}}
\newcommand{\qhl}[2]{\textcolor{#1}{\textbf{#2}}}
\newcommand{\qyes}{\textcolor{QOk}{\ding{51}}}
\newcommand{\qno}{\textcolor{QBad}{\ding{55}}}
\definecolor{QNl}{RGB}{160,170,180}
\newcommand{\qnl}{{\qtt\color{QNl}\textbackslash n}\allowbreak}
\newcommand{\qarrow}{\tikz{\fill[EvalText, fill opacity=0.22] (0,-5pt)--(6pt,-5pt)--(6pt,-11pt)--(13.5pt,0pt)--(6pt,11pt)--(6pt,5pt)--(0,5pt)--cycle;}}
\tcbset{qsec/.style={enhanced, frame hidden, colback=white, arc=5pt,
    borderline={0.6pt}{0pt}{QFrame, dash pattern=on 2.5pt off 1.5pt},
    left=3.5pt, right=3.5pt, top=6pt, bottom=3pt, before skip=0pt, after skip=8pt,
    attach boxed title to top left={xshift=9pt, yshift=-5pt},
    boxed title style={frame hidden, colback=white, left=2pt, right=2pt, top=0pt, bottom=0pt},
    coltitle=black, fonttitle=\sffamily\bfseries\footnotesize},
  qcard/.style={enhanced, boxrule=0.5pt, arc=3pt, left=3pt, right=3pt, top=0.3pt, bottom=1.5pt,
    toptitle=1.3pt, bottomtitle=0pt, titlerule=0pt, fonttitle=\sffamily\bfseries\scriptsize,
    fontupper=\sffamily\scriptsize\raggedright\color{InkText}, before skip=0pt, after skip=0pt, width=\linewidth}}
\newtcolorbox{qcardQ}[2][]{qcard, colback=EvalPanel, colframe=EvalLine, colbacktitle=EvalPanel, coltitle=EvalText, title={\qstrut Question\hfill#2}, #1}
\newtcolorbox{qcardBase}[2][]{qcard, colback=QBaseCard, colframe=QBaseLine, colbacktitle=QBaseCard, coltitle=QBaseEdge, title={\qstrut Base\hfill#2}, #1}
\newtcolorbox{qcardWsp}[2][]{qcard, colback=QWspCard, colframe=QWspLine, colbacktitle=QWspCard, coltitle=QWspEdge, title={\qstrut WSP\hfill#2}, #1}
\newtcolorbox{qcardGrpo}[2][]{qcard, colback=QGrpoCard, colframe=QGrpoLine, colbacktitle=QGrpoCard, coltitle=QGrpoEdge, title={\qstrut GRPO\hfill#2}, #1}

\begin{figure*}[t]
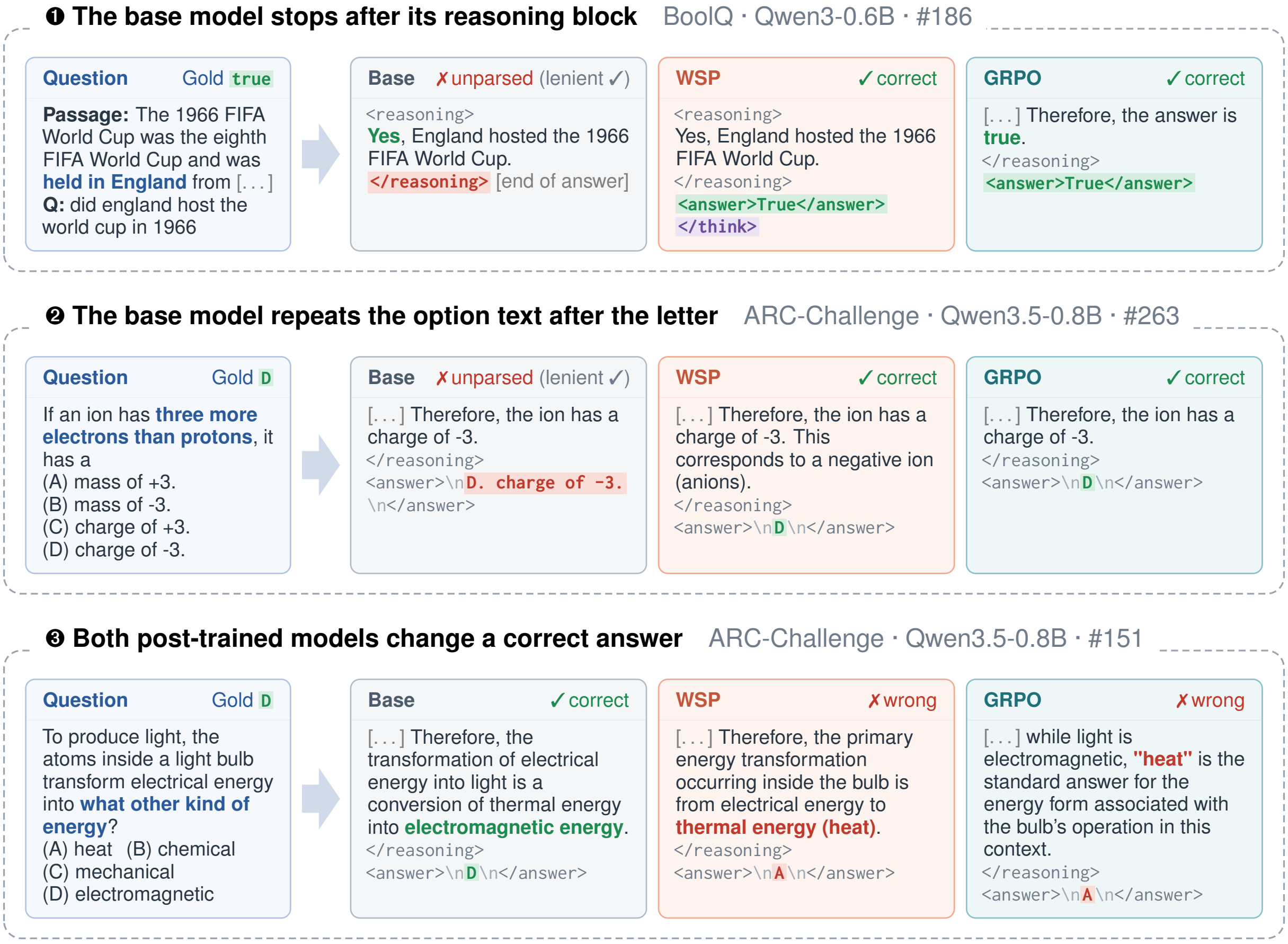

\centering
\begin{tcolorbox}[qsec, title={\ding{202}\ The base model stops after its reasoning block\quad{\mdseries\color{QTag}BoolQ \textperiodcentered{} Qwen3-0.6B \textperiodcentered{} \#186}}]
\begin{minipage}[c]{0.215\linewidth}\begin{qcardQ}[equal height group=qrow1]{{\mdseries Gold} \qchip{QOk}{QOkBg}{true}}\textbf{Passage:} The 1966 FIFA World Cup was the eighth FIFA World Cup and was \qhl{EvalText}{held in England} from \omitted{\dots}\newline \textbf{Q:} did england host the world cup in 1966\end{qcardQ}\end{minipage}\hfill
\begin{minipage}[c]{0.03\linewidth}\centering\qarrow\end{minipage}\hfill
\begin{minipage}[c]{0.24\linewidth}\begin{qcardBase}[equal height group=qrow1]{{\mdseries\qno\,\textcolor{QBad}{unparsed}\ \textcolor{QTag}{(lenient~\ding{51})}}}\qtag{\textless{}reasoning\textgreater{}}\newline \qhl{QOk}{Yes}, England hosted the 1966 FIFA World Cup.\newline \qchip{QBad}{QBadBg}{\textless{}/reasoning\textgreater{}} \omitted{end of answer}\end{qcardBase}\end{minipage}\hfill
\begin{minipage}[c]{0.24\linewidth}\begin{qcardWsp}[equal height group=qrow1]{{\mdseries\qyes\,\textcolor{QOk}{correct}}}\qtag{\textless{}reasoning\textgreater{}}\newline Yes, England hosted the 1966 FIFA World Cup.\newline \qtag{\textless{}/reasoning\textgreater{}}\newline \qchip{QOk}{QOkBg}{\textless{}answer\textgreater{}True\textless{}/answer\textgreater{}}\qchip{QOdd}{QOddBg}{\textless{}/think\textgreater{}}\end{qcardWsp}\end{minipage}\hfill
\begin{minipage}[c]{0.24\linewidth}\begin{qcardGrpo}[equal height group=qrow1]{{\mdseries\qyes\,\textcolor{QOk}{correct}}}\omitted{\dots}\ Therefore, the answer is \qhl{QOk}{true}.\newline \qtag{\textless{}/reasoning\textgreater{}}\newline \qchip{QOk}{QOkBg}{\textless{}answer\textgreater{}True\textless{}/answer\textgreater{}}\end{qcardGrpo}\end{minipage}
\end{tcolorbox}
\begin{tcolorbox}[qsec, title={\ding{203}\ The base model repeats the option text after the letter\quad{\mdseries\color{QTag}ARC-Challenge \textperiodcentered{} Qwen3.5-0.8B \textperiodcentered{} \#263}}]
\begin{minipage}[c]{0.215\linewidth}\begin{qcardQ}[equal height group=qrow2]{{\mdseries Gold} \qchip{QOk}{QOkBg}{D}}If an ion has \qhl{EvalText}{three more electrons than protons}, it has a\newline \mbox{(A) mass of +3.}\hskip 0.7em plus 0.3em\relax \mbox{(B) mass of -3.}\hskip 0.7em plus 0.3em\relax \mbox{(C) charge of +3.}\hskip 0.7em plus 0.3em\relax \mbox{(D) charge of -3.}\end{qcardQ}\end{minipage}\hfill
\begin{minipage}[c]{0.03\linewidth}\centering\qarrow\end{minipage}\hfill
\begin{minipage}[c]{0.24\linewidth}\begin{qcardBase}[equal height group=qrow2]{{\mdseries\qno\,\textcolor{QBad}{unparsed}\ \textcolor{QTag}{(lenient~\ding{51})}}}\omitted{\dots}\ Therefore, the ion has a charge of -3.\newline \qtag{\textless{}/reasoning\textgreater{}}\newline \qtag{\textless{}answer\textgreater{}}\qnl{}\qchip{QBad}{QBadBg}{D. charge of -3.}\qnl{}\qtag{\textless{}/answer\textgreater{}}\end{qcardBase}\end{minipage}\hfill
\begin{minipage}[c]{0.24\linewidth}\begin{qcardWsp}[equal height group=qrow2]{{\mdseries\qyes\,\textcolor{QOk}{correct}}}\omitted{\dots}\ Therefore, the ion has a charge of -3. This corresponds to a negative ion (anions).\newline \qtag{\textless{}/reasoning\textgreater{}}\newline \qtag{\textless{}answer\textgreater{}}\qnl{}\qchip{QOk}{QOkBg}{D}\qnl{}\qtag{\textless{}/answer\textgreater{}}\end{qcardWsp}\end{minipage}\hfill
\begin{minipage}[c]{0.24\linewidth}\begin{qcardGrpo}[equal height group=qrow2]{{\mdseries\qyes\,\textcolor{QOk}{correct}}}\omitted{\dots}\ Therefore, the ion has a charge of -3.\newline \qtag{\textless{}/reasoning\textgreater{}}\newline \qtag{\textless{}answer\textgreater{}}\qnl{}\qchip{QOk}{QOkBg}{D}\qnl{}\qtag{\textless{}/answer\textgreater{}}\end{qcardGrpo}\end{minipage}
\end{tcolorbox}
\begin{tcolorbox}[qsec, title={\ding{204}\ Both post-trained models change a correct answer\quad{\mdseries\color{QTag}ARC-Challenge \textperiodcentered{} Qwen3.5-0.8B \textperiodcentered{} \#151}}]
\begin{minipage}[c]{0.215\linewidth}\begin{qcardQ}[equal height group=qrow3]{{\mdseries Gold} \qchip{QOk}{QOkBg}{D}}To produce light, the atoms inside a light bulb transform electrical energy into \qhl{EvalText}{what other kind of energy}?\newline \mbox{(A) heat}\hskip 0.7em plus 0.3em\relax \mbox{(B) chemical}\hskip 0.7em plus 0.3em\relax \mbox{(C) mechanical}\hskip 0.7em plus 0.3em\relax \mbox{(D) electromagnetic}\end{qcardQ}\end{minipage}\hfill
\begin{minipage}[c]{0.03\linewidth}\centering\qarrow\end{minipage}\hfill
\begin{minipage}[c]{0.24\linewidth}\begin{qcardBase}[equal height group=qrow3]{{\mdseries\qyes\,\textcolor{QOk}{correct}}}\omitted{\dots}\ Therefore, the transformation of electrical energy into light is a conversion of thermal energy into \qhl{QOk}{electromagnetic energy}.\newline \qtag{\textless{}/reasoning\textgreater{}}\newline \qtag{\textless{}answer\textgreater{}}\qnl{}\qchip{QOk}{QOkBg}{D}\qnl{}\qtag{\textless{}/answer\textgreater{}}\end{qcardBase}\end{minipage}\hfill
\begin{minipage}[c]{0.24\linewidth}\begin{qcardWsp}[equal height group=qrow3]{{\mdseries\qno\,\textcolor{QBad}{wrong}}}\omitted{\dots}\ Therefore, the primary energy transformation occurring inside the bulb is from electrical energy to \qhl{QBad}{thermal energy (heat)}.\newline \qtag{\textless{}/reasoning\textgreater{}}\newline \qtag{\textless{}answer\textgreater{}}\qnl{}\qchip{QBad}{QBadBg}{A}\qnl{}\qtag{\textless{}/answer\textgreater{}}\end{qcardWsp}\end{minipage}\hfill
\begin{minipage}[c]{0.24\linewidth}\begin{qcardGrpo}[equal height group=qrow3]{{\mdseries\qno\,\textcolor{QBad}{wrong}}}\omitted{\dots}\ while light is electromagnetic, \qhl{QBad}{"heat"} is the standard answer for the energy form associated with the bulb's operation in this context.\newline \qtag{\textless{}/reasoning\textgreater{}}\newline \qtag{\textless{}answer\textgreater{}}\qnl{}\qchip{QBad}{QBadBg}{A}\qnl{}\qtag{\textless{}/answer\textgreater{}}\end{qcardGrpo}\end{minipage}
\end{tcolorbox}
\vspace{-3pt}
\caption{Both methods recover correct but unparsed base answers (\ding{202}, \ding{203}), and both can also turn a correct answer wrong (\ding{204}).}
\label{fig:qualitative}
\end{figure*}

\FloatBarrier
\section{Delivered Edits and Agent Evidence}
\label{app:wsp-evidence}

\cref{tab:edits} lists the non-empty edits of the primary sessions, seven on the small Qwen models and eight on Gemma-3-270M and Qwen3.5-4B. They combine seven kinds of components: changing the end-of-turn or end-of-sequence row (seven edits); scaling rows of answer-format tokens such as tag pieces, option letters, and the period (five); down-weighting opening and hesitation words such as \textit{To}, \textit{However}, and \textit{Wait} (five); rescaling the query or key normalization of attention layers (three); changing the rows of the Boolean labels (two); editing the last MLP down-projection along token-embedding directions (two); and replacing the row of the prompt word \textit{carefully} with that of \textit{briefly} (one). The Target column gives the failures that the agent named in its notes for each edit: the model ends its turn before completing the final answer (Stop); the final answer lacks the required form, is malformed or repeated, or carries extra text (Format); the reasoning runs to the token limit (Length); the reasoning overturns its own earlier conclusion (Reversal); or the final label favors one class or contradicts the reasoning (Label). Every edit targets Stop, Format, or Length, and six also target Reversal or Label.

\cref{tab:evidence} lists the evidence the agent reported in its notes for its final decision on the small Qwen models. In the five sessions that delivered an empty edit, the agent had fixed a decision rule before its final comparison on unused practice questions, and no candidate met it.

\begin{table}[htp]
\centering
\tabsmall
\setlength{\tabcolsep}{5pt}
\begin{tabular}{llp{2.0cm}rp{0.425\textwidth}}
\toprule
Model & Benchmark & Target & Weights & Edit \\
\midrule
Qwen2.5 & BoolQ & \raggedright Stop, Format & 2,688 & \raggedright Rows \texttt{{\textless}} (27) and \texttt{{\textless}/} (522) $\times 1.15$; row \texttt{{\textless}{\textbar}im\_end{\textbar}{\textgreater}} (151645) $\times 0.90$. \tabularnewline
Qwen2.5 & ARC-Challenge & \raggedright Format, Reversal & 4,088,399 & \raggedright Row \texttt{To} (1249) $\times 0.8$; layer-23 MLP down-projection $W \leftarrow W - QQ^{\top}W$, with $Q$ an orthonormal basis of $g \odot (e_{\text{To}} - e_{\text{Answer}})$, $g \odot (e_{\text{The}} - e_{\text{Answer}})$, $g \odot (e_{\text{Let}} - e_{\text{Answer}})$, where $e$ are embedding rows and $g$ is the final RMSNorm weight. \tabularnewline
Qwen3 & GSM8K & \raggedright Stop & 1,024 & \raggedright Row \texttt{{\textless}{\textbar}im\_end{\textbar}{\textgreater}} (151645) $\times 0.70$. \tabularnewline
Qwen3 & MATH & \raggedright Stop, Format & 2,048 & \raggedright Row \texttt{{\textless}} (27) $\times 0.80$; row \texttt{{\textless}{\textbar}im\_end{\textbar}{\textgreater}} (151645) $\times 1.10$. \tabularnewline
Qwen3 & BoolQ & \raggedright Stop, Reversal & 5,120 & \raggedright Row \texttt{{\textless}{\textbar}im\_end{\textbar}{\textgreater}} (151645) $\times 0.5$; rows \texttt{However}, \texttt{ However}, \texttt{however}, \texttt{ however} (11209, 4354, 97836, 4764) $\times 0.85$. \tabularnewline
Qwen3 & ARC-Challenge & \raggedright Format, Label & 7,168 & \raggedright Row \texttt{.} (13) $\times 0.85$; row \texttt{{\textless}/} (522) $\times 1.30$; rows \texttt{{\textgreater}A}--\texttt{{\textgreater}E} (23465, 36721, 25630, 36495, 59384) $\times 0.75$. \tabularnewline
Qwen3.5 & ARC-Challenge & \raggedright Stop, Format, Length & 3,671,402 & \raggedright Row \texttt{{\textless}{\textbar}im\_end{\textbar}{\textgreater}} (248046) $\times 0.9$; rows \texttt{Wait}, \texttt{ Wait} (13784, 13428) $\times 0.5$; \texttt{q\_norm} of the six softmax-attention layers $w \leftarrow 1.1(1+w)-1$; layer-23 MLP down-projection $W_0 = 0.9\,W$, then $W = W_0 - 0.5\,u\,(e^{\top}W_0)/(e^{\top}u)$, where $e$ is the period-token direction and $u$ is $e$ orthogonalized against 17 fixed token directions. \tabularnewline
\midrule
Gemma-3-270M & GSM8K & \raggedright Format & 1,280 & \raggedright Rows \texttt{Here}, \texttt{ final} (8291, 1626) $\times 0.8$. \tabularnewline
Gemma-3-270M & MATH & \raggedright Format, Length & 1,459 & \raggedright \texttt{q\_norm} and \texttt{k\_norm} of the global-attention layers 5, 11, and 17 $w \leftarrow 0.9(1+w)-1$. \tabularnewline
Gemma-3-270M & BoolQ & \raggedright Stop, Format, Label & 1,918 & \raggedright Rows \texttt{True}, \texttt{False} (4339, 9277) set to $1.1\,e_{\texttt{{\textless}}} \pm p$, where $e_{\texttt{{\textless}}}$ is row 236820 and $p$ is $(e_{\texttt{Yes}} - e_{\texttt{No}})/2$ (rows 10784, 3771) without its projection on the three leading right singular vectors of the embedding matrix, rescaled to its norm; end-of-sequence row (1) replaced by row \texttt{reason} (27388). \tabularnewline
Gemma-3-270M & ARC-Challenge & \raggedright Stop, Format & 1,920 & \raggedright Row \texttt{{\textless}} (236820) $\times 0.8$; row \texttt{ answer} (3890) $\times 1.4$; row \texttt{{\textless}end\_of\_turn{\textgreater}} (106) $\times 1.2$. \tabularnewline
Qwen3.5-4B & GSM8K & \raggedright Length, Reversal & 2,042 & \raggedright \texttt{q\_norm} of the eight softmax-attention layers $w \leftarrow 1.1(1+w)-1$. \tabularnewline
Qwen3.5-4B & MATH & \raggedright Length & 2,559 & \raggedright Row \texttt{ carefully} (15060) replaced by row \texttt{ briefly} (25899). \tabularnewline
Qwen3.5-4B & BoolQ & \raggedright Format, Label & 10,179 & \raggedright Rows \texttt{True}, \texttt{False}, \texttt{true}, \texttt{false} (2434, 3913, 1802, 3721) turned toward rows \texttt{Yes}, \texttt{No}, \texttt{yes}, \texttt{no}: $e \leftarrow \lVert e\rVert\, d/\lVert d\rVert$ with $d = 0.75\, e/\lVert e\rVert + 0.25\, e'/\lVert e'\rVert$. \tabularnewline
Qwen3.5-4B & ARC-Challenge & \raggedright Length & 10,240 & \raggedright Rows \texttt{ **}, \texttt{Let}, \texttt{Wait}, \texttt{Actually} (2972, 9764, 13784, 50821) $\times 0.5$. \tabularnewline
\bottomrule
\end{tabular}
\caption{Every non-empty WSP edit targets at least one Stop, Format, or Length failure; token ids are in parentheses.}
\label{tab:edits}
\end{table}

\begin{table}[!htp]
\centering
\tabsmall
\setlength{\tabcolsep}{2.9pt}
\begin{tabular}{lllcccp{3.8cm}}
\toprule
Model & Benchmark & Questions & Base & Edit & Held-out gain (pp) & Note \\
\midrule
Qwen2.5 & GSM8K & 1,536 unused & 761 & 761 & +0.00 & best candidates 767 and 755; empty edit delivered \\
Qwen2.5 & MATH & 1,024 unused & 302 & 301 & +0.00 & candidate below base; empty edit delivered \\
Qwen2.5 & BoolQ & 3,072 unused & 765 & 1,815 & +31.65 &  \\
Qwen2.5 & ARC-Challenge & 1,119 (two batchings) & 381 / 370 & 475 / 481 & +9.04 & also used for selection \\
Qwen3 & GSM8K & 2,560 unused & 1,137 & 1,420 & +10.08 &  \\
Qwen3 & MATH & 1,536 unused & 598 & 654 & +5.34 &  \\
Qwen3 & BoolQ & 1,536 unused & 731 & 1,105 & +23.39 &  \\
Qwen3 & ARC-Challenge & 1,119 (all) & 482 & 709 & +21.76 & also used for selection \\
Qwen3.5 & GSM8K & 4,401 unused & 2,580 & 2,580 & +0.00 & candidate tied base; empty edit delivered \\
Qwen3.5 & MATH & 2,560 unused & 958 & 989 / 992 & +0.00 & two candidates, $p \ge 0.057$; empty edit delivered \\
Qwen3.5 & BoolQ & 6,144 unused & 4,662 & 4,675 & +0.00 & $p = 0.52$; empty edit delivered \\
Qwen3.5 & ARC-Challenge & 1,119 (all) & 726 & 844 & +13.05 & 804 under a second batching \\
\bottomrule
\end{tabular}
\caption{The agent's final practice comparison, taken from its notes, is listed with each edit's held-out gain; Base and Edit count strictly correct answers.}
\label{tab:evidence}
\end{table}

\FloatBarrier
\section{Ablation, Transfer, and Question-Order Results}
\label{app:extra}

\textbf{Component ablation.} The operator wrote the variants; they are not deliverables of the agent. A variant applies a subset of the components of the delivered script, computed in the same way from the base weights (float32 arithmetic, rounding to bf16), and applying all components reproduces each of the six multi-component small-Qwen edits tensor for tensor. \cref{tab:ablation-full} gives the accuracies of every variant and its paired comparisons with the base model and the full edit.

\textbf{Cross-task transfer.} Each small-Qwen GRPO adapter or non-empty WSP edit is applied to its base model, and the resulting model is evaluated on the three other benchmarks with the prompt, token limit, and graders of the evaluated benchmark (\cref{tab:transfer-grpo,tab:transfer-wsp}).

\begin{figure}[!ht]
  \centering
  \includegraphics{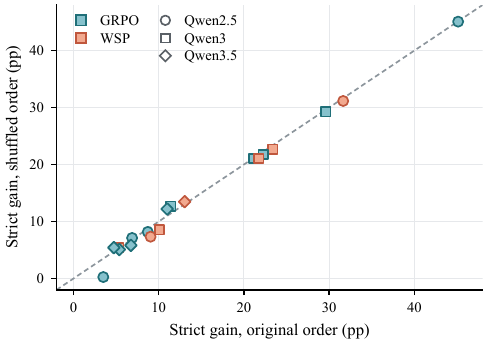}
  \caption{Strict gains over the base model barely change when the held-out questions are shuffled.}
  \label{fig:order}
\end{figure}

\textbf{Shuffled question order.} For the small Qwen models, the held-out questions are shuffled with a fixed seed before they are split into batches of 64; all other settings are those of the main evaluation. \cref{fig:order} compares the strict gains over the base model in the two orders, and \cref{tab:order-full} gives all results.

\begin{table*}[!ht]
\centering
\tabfoot
\setlength{\tabcolsep}{3.0pt}
\begin{tabular}{lrcccccccc}
\toprule
 & & & & & \multicolumn{3}{c}{vs.\ base} & \multicolumn{2}{c}{vs.\ full edit} \\
\cmidrule(lr){6-8}\cmidrule(lr){9-10}
Variant & Weights & Strict & Lenient & Parse & Gained / lost & $p$ & $p_{\mathrm{len}}$ & Gained / lost & $p$ \\
\midrule
\multicolumn{10}{l}{\textit{Qwen2.5-0.5B-Instruct, BoolQ} (base model: 25.32, 41.01, 47.80; full edit: 56.97, 57.37, 98.90)}\\
\texttt{<}, \texttt{</} only & 1,792 & 55.17 & 57.25 & 95.54 & 1,185 / 209 & $1.2\times 10^{-165}$ & $2.4\times 10^{-56}$ & 120 / 179 & $7.7\times 10^{-4}$ \\
End-of-turn only & 896 & 30.12 & 46.67 & 57.22 & 337 / 180 & $4.7\times 10^{-12}$ & $2.1\times 10^{-16}$ & 218 / 1,096 & $5.4\times 10^{-141}$ \\
\multicolumn{10}{l}{\textit{Qwen2.5-0.5B-Instruct, ARC-Challenge} (base model: 32.76, 40.36, 78.24; full edit: 41.81, 46.25, 88.57)}\\
\texttt{To} only & 896 & 40.87 & 46.16 & 85.75 & 204 / 109 & $8.6\times 10^{-8}$ & $1.4\times 10^{-4}$ & 64 / 75 & 0.40 \\
Projection only & 4,087,503 & 38.48 & 45.14 & 83.02 & 188 / 121 & $1.6\times 10^{-4}$ & 0.0011 & 65 / 104 & 0.0033 \\
\multicolumn{10}{l}{\textit{Qwen3-0.6B, MATH} (base model: 40.28, 46.44, 80.82; full edit: 45.62, 46.74, 93.68)}\\
\texttt{<} only & 1,024 & 43.92 & 46.32 & 88.92 & 425 / 243 & $1.8\times 10^{-12}$ & 0.82 & 201 / 286 & $1.4\times 10^{-4}$ \\
End-of-turn only & 1,024 & 40.30 & 45.80 & 82.90 & 263 / 262 & 1 & 0.15 & 207 / 473 & $7.3\times 10^{-25}$ \\
\multicolumn{10}{l}{\textit{Qwen3-0.6B, BoolQ} (base model: 46.67, 61.13, 67.13; full edit: 70.06, 71.47, 98.17)}\\
End-of-turn only & 1,024 & 69.72 & 71.01 & 98.29 & 828 / 74 & $4.4\times 10^{-162}$ & $7.0\times 10^{-56}$ & 79 / 90 & 0.44 \\
\textit{however} only & 4,096 & 46.79 & 62.20 & 66.02 & 109 / 105 & 0.84 & 0.014 & 78 / 839 & $7.0\times 10^{-162}$ \\
\multicolumn{10}{l}{\textit{Qwen3-0.6B, ARC-Challenge} (base model: 39.16, 58.96, 67.06; full edit: 60.92, 61.26, 97.27)}\\
\texttt{</} only & 1,024 & 57.76 & 58.70 & 96.33 & 249 / 31 & $1.9\times 10^{-43}$ & 0.82 & 88 / 125 & 0.013 \\
w/o \texttt{</} & 6,144 & 57.25 & 61.77 & 91.21 & 314 / 102 & $3.4\times 10^{-26}$ & 0.022 & 41 / 84 & $1.5\times 10^{-4}$ \\
w/o period & 6,144 & 49.40 & 61.18 & 80.20 & 219 / 99 & $1.4\times 10^{-11}$ & 0.042 & 53 / 188 & $6.7\times 10^{-19}$ \\
w/o \texttt{>A}--\texttt{>E} & 2,048 & 59.81 & 60.15 & 98.89 & 289 / 47 & $1.2\times 10^{-43}$ & 0.25 & 66 / 79 & 0.32 \\
\multicolumn{10}{l}{\textit{Qwen3.5-0.8B, ARC-Challenge} (base model: 59.90, 73.21, 77.73; full edit: 72.95, 74.66, 92.92)}\\
End-of-turn only & 1,024 & 67.32 & 72.01 & 88.31 & 146 / 59 & $1.1\times 10^{-9}$ & 0.26 & 79 / 145 & $1.2\times 10^{-5}$ \\
w/o end-of-turn & 3,670,378 & 64.68 & 73.21 & 83.02 & 173 / 117 & 0.0012 & 1 & 53 / 150 & $6.3\times 10^{-12}$ \\
w/o \textit{Wait} & 3,669,354 & 72.70 & 74.83 & 92.24 & 229 / 79 & $4.4\times 10^{-18}$ & 0.20 & 1 / 4 & 0.38 \\
w/o \texttt{q\_norm} & 3,669,871 & 71.50 & 72.87 & 92.49 & 221 / 85 & $4.2\times 10^{-15}$ & 0.83 & 89 / 106 & 0.25 \\
w/o MLP change & 4,603 & 68.94 & 73.38 & 88.99 & 187 / 81 & $8.1\times 10^{-11}$ & 0.94 & 85 / 132 & 0.0017 \\
\bottomrule
\end{tabular}
\caption{All ablation variants are evaluated on the held-out sets and compared with the base model and the full edit.}
\label{tab:ablation-full}
\end{table*}

\begin{table*}[!htp]
\centering
\tabfoot
\setlength{\tabcolsep}{2.8pt}
\begin{tabular}{lllccccccccc}
\toprule
 & & & \multicolumn{2}{c}{Strict} & \multicolumn{2}{c}{Lenient} & \multicolumn{2}{c}{Parse} & & & \\
\cmidrule(lr){4-5}\cmidrule(lr){6-7}\cmidrule(lr){8-9}
Model & Trained on & Evaluated on & Base & Model & Base & Model & Base & Model & Gained / lost & $p$ & $p_{\mathrm{len}}$ \\
\midrule
Qwen2.5 & GSM8K & MATH & 25.04 & 29.40 & 26.28 & 29.78 & 91.90 & 94.64 & 580 / 362 & $1.2\times 10^{-12}$ & $9.6\times 10^{-9}$ \\
 & GSM8K & BoolQ & 25.32 & 18.32 & 41.01 & 40.21 & 47.80 & 35.81 & 291 / 520 & $7.7\times 10^{-16}$ & 0.40 \\
 & GSM8K & ARC-C & 32.76 & 31.83 & 40.36 & 42.83 & 78.24 & 73.98 & 147 / 158 & 0.57 & 0.10 \\
 & MATH & GSM8K & 36.69 & 42.99 & 38.82 & 44.88 & 83.62 & 91.89 & 216 / 133 & $1.0\times 10^{-5}$ & $2.1\times 10^{-5}$ \\
 & MATH & BoolQ & 25.32 & 20.86 & 41.01 & 43.03 & 47.80 & 40.73 & 365 / 511 & $9.1\times 10^{-7}$ & 0.038 \\
 & MATH & ARC-C & 32.76 & 30.29 & 40.36 & 43.34 & 78.24 & 70.99 & 151 / 180 & 0.12 & 0.059 \\
 & BoolQ & GSM8K & 36.69 & 36.77 & 38.82 & 40.03 & 83.62 & 82.56 & 137 / 136 & 1 & 0.36 \\
 & BoolQ & MATH & 25.04 & 25.52 & 26.28 & 26.52 & 91.90 & 92.68 & 407 / 383 & 0.41 & 0.69 \\
 & BoolQ & ARC-C & 32.76 & 31.23 & 40.36 & 43.34 & 78.24 & 74.32 & 154 / 172 & 0.35 & 0.0498 \\
 & ARC-C & GSM8K & 36.69 & 37.30 & 38.82 & 39.80 & 83.62 & 83.32 & 106 / 98 & 0.62 & 0.40 \\
 & ARC-C & MATH & 25.04 & 24.60 & 26.28 & 25.76 & 91.90 & 91.92 & 264 / 286 & 0.37 & 0.29 \\
 & ARC-C & BoolQ & 25.32 & 20.95 & 41.01 & 38.78 & 47.80 & 40.24 & 136 / 279 & $1.9\times 10^{-12}$ & $5.3\times 10^{-4}$ \\
\midrule
Qwen3 & GSM8K & MATH & 40.28 & 48.78 & 46.44 & 50.50 & 80.82 & 90.00 & 707 / 282 & $9.8\times 10^{-43}$ & $1.6\times 10^{-12}$ \\
 & GSM8K & BoolQ & 46.67 & 54.28 & 61.13 & 64.19 & 67.13 & 78.41 & 453 / 204 & $1.2\times 10^{-22}$ & $3.4\times 10^{-6}$ \\
 & GSM8K & ARC-C & 39.16 & 47.53 & 58.96 & 61.18 & 67.06 & 78.75 & 160 / 62 & $3.6\times 10^{-11}$ & 0.027 \\
 & MATH & GSM8K & 42.30 & 58.45 & 53.68 & 61.33 & 75.28 & 93.56 & 268 / 55 & $8.9\times 10^{-35}$ & $1.2\times 10^{-11}$ \\
 & MATH & BoolQ & 46.67 & 58.13 & 61.13 & 67.37 & 67.13 & 82.97 & 595 / 220 & $1.2\times 10^{-40}$ & $8.3\times 10^{-18}$ \\
 & MATH & ARC-C & 39.16 & 49.32 & 58.96 & 59.81 & 67.06 & 81.48 & 175 / 56 & $1.9\times 10^{-15}$ & 0.42 \\
 & BoolQ & GSM8K & 42.30 & 40.79 & 53.68 & 53.07 & 75.28 & 74.30 & 95 / 115 & 0.19 & 0.57 \\
 & BoolQ & MATH & 40.28 & 41.72 & 46.44 & 46.36 & 80.82 & 83.36 & 390 / 318 & 0.0076 & 0.90 \\
 & BoolQ & ARC-C & 39.16 & 48.04 & 58.96 & 60.84 & 67.06 & 80.46 & 160 / 56 & $8.6\times 10^{-13}$ & 0.067 \\
 & ARC-C & GSM8K & 42.30 & 43.06 & 53.68 & 53.22 & 75.28 & 78.01 & 83 / 73 & 0.47 & 0.61 \\
 & ARC-C & MATH & 40.28 & 41.12 & 46.44 & 46.08 & 80.82 & 82.76 & 314 / 272 & 0.090 & 0.45 \\
 & ARC-C & BoolQ & 46.67 & 64.65 & 61.13 & 69.17 & 67.13 & 91.38 & 662 / 74 & $5.9\times 10^{-119}$ & $7.3\times 10^{-40}$ \\
\midrule
Qwen3.5 & GSM8K & MATH & 40.84 & 42.74 & 41.72 & 43.74 & 68.60 & 64.84 & 498 / 403 & 0.0017 & 0.0010 \\
 & GSM8K & BoolQ & 76.33 & 76.02 & 76.36 & 76.30 & 99.66 & 99.24 & 150 / 160 & 0.61 & 0.95 \\
 & GSM8K & ARC-C & 59.90 & 70.14 & 73.21 & 72.53 & 77.73 & 89.51 & 199 / 79 & $4.1\times 10^{-13}$ & 0.61 \\
 & MATH & GSM8K & 57.09 & 61.26 & 57.62 & 62.77 & 90.30 & 84.31 & 164 / 109 & 0.0010 & $5.8\times 10^{-5}$ \\
 & MATH & BoolQ & 76.33 & 76.06 & 76.36 & 76.33 & 99.66 & 98.87 & 193 / 202 & 0.69 & 1 \\
 & MATH & ARC-C & 59.90 & 71.16 & 73.21 & 74.74 & 77.73 & 87.80 & 222 / 90 & $5.0\times 10^{-14}$ & 0.22 \\
 & BoolQ & GSM8K & 57.09 & 58.76 & 57.62 & 59.36 & 90.30 & 89.69 & 130 / 108 & 0.17 & 0.15 \\
 & BoolQ & MATH & 40.84 & 42.18 & 41.72 & 43.00 & 68.60 & 67.52 & 467 / 400 & 0.025 & 0.034 \\
 & BoolQ & ARC-C & 59.90 & 70.56 & 73.21 & 74.91 & 77.73 & 85.49 & 201 / 76 & $3.4\times 10^{-14}$ & 0.16 \\
 & ARC-C & GSM8K & 57.09 & 56.86 & 57.62 & 57.70 & 90.30 & 89.46 & 98 / 101 & 0.89 & 1 \\
 & ARC-C & MATH & 40.84 & 41.20 & 41.72 & 41.84 & 68.60 & 68.38 & 358 / 340 & 0.52 & 0.85 \\
 & ARC-C & BoolQ & 76.33 & 76.73 & 76.36 & 76.85 & 99.66 & 99.57 & 138 / 125 & 0.46 & 0.35 \\
\bottomrule
\end{tabular}
\caption{Each GRPO adapter, loaded on its base model, is evaluated on the other three benchmarks; $p_{\mathrm{len}}$ uses the lenient grader.}
\label{tab:transfer-grpo}
\end{table*}

\begin{table*}[tp]
\centering
\tabfoot
\setlength{\tabcolsep}{2.8pt}
\begin{tabular}{lllccccccccc}
\toprule
 & & & \multicolumn{2}{c}{Strict} & \multicolumn{2}{c}{Lenient} & \multicolumn{2}{c}{Parse} & & & \\
\cmidrule(lr){4-5}\cmidrule(lr){6-7}\cmidrule(lr){8-9}
Model & Chosen on & Evaluated on & Base & Model & Base & Model & Base & Model & Gained / lost & $p$ & $p_{\mathrm{len}}$ \\
\midrule
Qwen2.5 & BoolQ & GSM8K & 36.69 & 31.92 & 38.82 & 39.50 & 83.62 & 74.15 & 83 / 146 & $3.8\times 10^{-5}$ & 0.57 \\
 & BoolQ & MATH & 25.04 & 25.26 & 26.28 & 26.72 & 91.90 & 91.14 & 300 / 289 & 0.68 & 0.38 \\
 & BoolQ & ARC-C & 32.76 & 33.19 & 40.36 & 40.87 & 78.24 & 79.44 & 122 / 117 & 0.80 & 0.74 \\
 & ARC-C & GSM8K & 36.69 & 36.39 & 38.82 & 39.65 & 83.62 & 83.09 & 170 / 174 & 0.87 & 0.59 \\
 & ARC-C & MATH & 25.04 & 22.38 & 26.28 & 24.36 & 91.90 & 87.64 & 469 / 602 & $5.4\times 10^{-5}$ & 0.0033 \\
 & ARC-C & BoolQ & 25.32 & 27.40 & 41.01 & 45.05 & 47.80 & 54.50 & 457 / 389 & 0.021 & $5.3\times 10^{-6}$ \\
Qwen3 & GSM8K & MATH & 40.28 & 40.16 & 46.44 & 46.36 & 80.82 & 83.96 & 451 / 457 & 0.87 & 0.89 \\
 & GSM8K & BoolQ & 46.67 & 68.87 & 61.13 & 70.61 & 67.13 & 97.55 & 790 / 64 & $5.2\times 10^{-160}$ & $4.6\times 10^{-52}$ \\
 & GSM8K & ARC-C & 39.16 & 40.10 & 58.96 & 59.39 & 67.06 & 68.09 & 56 / 45 & 0.32 & 0.64 \\
 & MATH & GSM8K & 42.30 & 48.90 & 53.68 & 53.53 & 75.28 & 90.52 & 147 / 60 & $1.3\times 10^{-9}$ & 0.92 \\
 & MATH & BoolQ & 46.67 & 59.24 & 61.13 & 65.78 & 67.13 & 87.34 & 789 / 378 & $7.3\times 10^{-34}$ & $1.3\times 10^{-7}$ \\
 & MATH & ARC-C & 39.16 & 32.25 & 58.96 & 52.90 & 67.06 & 54.69 & 131 / 212 & $1.4\times 10^{-5}$ & $1.9\times 10^{-5}$ \\
 & BoolQ & GSM8K & 42.30 & 46.47 & 53.68 & 51.10 & 75.28 & 83.85 & 149 / 94 & $5.1\times 10^{-4}$ & 0.0011 \\
 & BoolQ & MATH & 40.28 & 12.44 & 46.44 & 46.28 & 80.82 & 30.98 & 179 / 1,571 & $8.2\times 10^{-278}$ & 0.75 \\
 & BoolQ & ARC-C & 39.16 & 37.37 & 58.96 & 59.64 & 67.06 & 61.69 & 51 / 72 & 0.071 & 0.42 \\
 & ARC-C & GSM8K & 42.30 & 36.92 & 53.68 & 55.57 & 75.28 & 63.99 & 102 / 173 & $2.2\times 10^{-5}$ & 0.060 \\
 & ARC-C & MATH & 40.28 & 39.88 & 46.44 & 45.26 & 80.82 & 82.64 & 381 / 401 & 0.50 & 0.016 \\
 & ARC-C & BoolQ & 46.67 & 41.99 & 61.13 & 56.18 & 67.13 & 61.31 & 335 / 488 & $1.1\times 10^{-7}$ & $1.3\times 10^{-10}$ \\
Qwen3.5 & ARC-C & GSM8K & 57.09 & 58.53 & 57.62 & 58.91 & 90.30 & 91.74 & 144 / 125 & 0.27 & 0.33 \\
 & ARC-C & MATH & 40.84 & 40.46 & 41.72 & 41.20 & 68.60 & 72.66 & 478 / 497 & 0.56 & 0.43 \\
 & ARC-C & BoolQ & 76.33 & 75.47 & 76.36 & 75.54 & 99.66 & 99.79 & 211 / 239 & 0.20 & 0.22 \\
\bottomrule
\end{tabular}
\caption{The non-empty WSP edits are transferred as in \cref{tab:transfer-grpo}.}
\label{tab:transfer-wsp}
\end{table*}

\begin{table*}[t]
\centering
\tabfoot
\setlength{\tabcolsep}{2.5pt}
\begin{tabular}{llccccccccc}
\toprule
 & & \multicolumn{2}{c}{Strict} & \multicolumn{2}{c}{Lenient} & & \multicolumn{2}{c}{vs.\ original} & \multicolumn{2}{c}{vs.\ base} \\
\cmidrule(lr){3-4}\cmidrule(lr){5-6}\cmidrule(lr){8-9}\cmidrule(lr){10-11}
Setting & Method & Original & Shuffled & Original & Shuffled & Same text & Gained / lost & $p$ & Gained / lost & $p$ \\
\midrule
Qwen2.5 GSM8K & Base & 36.69 & 37.76 & 38.82 & 39.80 & 300 & 94 / 80 & 0.32 & -- & -- \\
 & GRPO & 45.41 & 45.94 & 45.64 & 46.32 & 395 & 67 / 60 & 0.59 & 228 / 120 & $7.4\times 10^{-9}$ \\
Qwen2.5 MATH & Base & 25.04 & 24.34 & 26.28 & 25.90 & 786 & 271 / 306 & 0.16 & -- & -- \\
 & GRPO & 31.92 & 31.46 & 32.16 & 31.76 & 1,028 & 235 / 258 & 0.32 & 697 / 341 & $9.0\times 10^{-29}$ \\
Qwen2.5 BoolQ & Base & 25.32 & 25.41 & 41.01 & 41.28 & 1,438 & 179 / 176 & 0.92 & -- & -- \\
 & GRPO & 70.46 & 70.49 & 70.46 & 70.49 & 2,339 & 62 / 61 & 1 & 1,673 / 199 & $4.8\times 10^{-290}$ \\
 & WSP & 56.97 & 56.57 & 57.37 & 57.13 & 2,263 & 120 / 133 & 0.45 & 1,213 / 194 & $2.6\times 10^{-180}$ \\
Qwen2.5 ARC-C & Base & 32.76 & 34.13 & 40.36 & 42.06 & 195 & 95 / 79 & 0.26 & -- & -- \\
 & GRPO & 36.26 & 34.39 & 44.28 & 42.15 & 210 & 84 / 106 & 0.13 & 112 / 109 & 0.89 \\
 & WSP & 41.81 & 41.47 & 46.25 & 46.33 & 300 & 38 / 42 & 0.74 & 217 / 131 & $4.7\times 10^{-6}$ \\
Qwen3 GSM8K & Base & 42.30 & 42.76 & 53.68 & 54.36 & 632 & 62 / 56 & 0.65 & -- & -- \\
 & GRPO & 63.46 & 63.84 & 63.68 & 63.99 & 589 & 40 / 35 & 0.64 & 335 / 57 & $5.3\times 10^{-49}$ \\
 & WSP & 52.39 & 51.33 & 54.36 & 53.53 & 593 & 37 / 51 & 0.17 & 158 / 45 & $6.3\times 10^{-16}$ \\
Qwen3 MATH & Base & 40.28 & 40.02 & 46.44 & 46.08 & 1,520 & 232 / 245 & 0.58 & -- & -- \\
 & GRPO & 51.70 & 52.74 & 52.10 & 53.00 & 1,435 & 275 / 223 & 0.022 & 879 / 243 & $5.9\times 10^{-85}$ \\
 & WSP & 45.62 & 45.44 & 46.74 & 46.40 & 1,612 & 215 / 224 & 0.70 & 477 / 206 & $1.2\times 10^{-25}$ \\
Qwen3 BoolQ & Base & 46.67 & 47.16 & 61.13 & 61.50 & 1,844 & 207 / 191 & 0.45 & -- & -- \\
 & GRPO & 76.30 & 76.39 & 76.30 & 76.39 & 1,969 & 50 / 47 & 0.84 & 1,091 / 135 & $3.0\times 10^{-186}$ \\
 & WSP & 70.06 & 69.88 & 71.47 & 71.28 & 1,833 & 82 / 88 & 0.70 & 864 / 121 & $6.4\times 10^{-139}$ \\
Qwen3 ARC-C & Base & 39.16 & 39.68 & 58.96 & 59.47 & 553 & 56 / 50 & 0.63 & -- & -- \\
 & GRPO & 61.43 & 61.43 & 61.60 & 61.60 & 541 & 25 / 25 & 1 & 285 / 30 & $2.7\times 10^{-53}$ \\
 & WSP & 60.92 & 60.75 & 61.26 & 61.01 & 661 & 34 / 36 & 0.90 & 318 / 71 & $2.0\times 10^{-38}$ \\
Qwen3.5 GSM8K & Base & 57.09 & 56.25 & 57.62 & 57.32 & 470 & 58 / 69 & 0.37 & -- & -- \\
 & GRPO & 62.47 & 61.33 & 63.84 & 62.17 & 442 & 55 / 70 & 0.21 & 165 / 98 & $4.3\times 10^{-5}$ \\
Qwen3.5 MATH & Base & 40.84 & 40.90 & 41.72 & 41.72 & 906 & 288 / 285 & 0.93 & -- & -- \\
 & GRPO & 47.58 & 46.72 & 48.64 & 47.48 & 846 & 283 / 326 & 0.089 & 676 / 385 & $3.3\times 10^{-19}$ \\
Qwen3.5 BoolQ & Base & 76.33 & 75.93 & 76.36 & 76.12 & 1,622 & 84 / 97 & 0.37 & -- & -- \\
 & GRPO & 81.07 & 81.35 & 81.28 & 81.47 & 1,755 & 85 / 76 & 0.53 & 326 / 149 & $3.1\times 10^{-16}$ \\
Qwen3.5 ARC-C & Base & 59.90 & 58.79 & 73.21 & 71.25 & 202 & 78 / 91 & 0.36 & -- & -- \\
 & GRPO & 70.90 & 70.99 & 72.70 & 72.61 & 206 & 62 / 61 & 1 & 200 / 57 & $8.3\times 10^{-20}$ \\
 & WSP & 72.95 & 72.27 & 74.66 & 73.72 & 196 & 59 / 67 & 0.53 & 225 / 67 & $4.0\times 10^{-21}$ \\
\bottomrule
\end{tabular}
\caption{Shuffling the held-out questions before batching moves strict accuracy by at most 1.88 points; Same text counts answers that keep their exact text.}
\label{tab:order-full}
\end{table*}

\FloatBarrier
\section{Repeated Sessions and Training-Free Baselines}
\label{app:repeats}

Each setting of the three small Qwen models has three independent WSP sessions with identical briefs, practice sets, tools, budgets, and operator messages; no session sees the history, notes, or edits of another. \cref{tab:repeats} lists their held-out results.

\cref{tab:simple} lists the training-free baselines on the small Qwen models, evaluated on the full held-out sets with the protocol of \cref{sec:protocol}. The end-of-turn baselines add $\pm 1$ to the end-of-turn logit. The prompt baseline appends the format instructions in \cref{app:prompts} to the system prompt, and constrained decoding reserves 128 tokens of the token limit for the final answer on MATH and 64 tokens on the other benchmarks. All four baselines were fixed before the held-out evaluation, using only development questions from the training files. On Qwen3 GSM8K and MATH, the format instructions make most answers stop before the closing answer tag, so the parse rate falls to 6.67\% and 33.94\%.

\begin{table}[!ht]
\centering
\tabsmall
\setlength{\tabcolsep}{4.2pt}
\begin{tabular}{lrcccccr}
\toprule
Benchmark & $U(\theta_0)$ & Base & GRPO & Session 1 & Session 2 & Session 3 & Weights \\
\midrule
\multicolumn{8}{l}{\textit{Qwen2.5-0.5B-Instruct}}\\
GSM8K & 2.12 & 36.69 & 45.41 & 36.69$^{\circ}$ & 37.07 & 36.69$^{\circ}$ & 0 / 128 / 0 \\
MATH & 1.24 & 25.04 & 31.92 & 25.04$^{\circ}$ & 25.26$^{*}$ & 25.04$^{\circ}$ & 0 / 896 / 0 \\
BoolQ & 15.69 & 25.32 & 70.46 & 56.97$^{*}$ & 58.56$^{*}$ & 57.95$^{*}$ & 2,688 / 6,272 / 54,134,528 \\
ARC-Challenge & 7.59 & 32.76 & 36.26 & 41.81$^{*}$ & 41.55$^{*}$ & 44.28$^{*}$ & 4,088,399 / 2,688 / 3,221,979 \\
\midrule
\multicolumn{8}{l}{\textit{Qwen3-0.6B}}\\
GSM8K & 11.37 & 42.30 & 63.46 & 52.39$^{*}$ & 52.39$^{*}$ & 52.08$^{*}$ & 1,024 / 1,024 / 2,047 \\
MATH & 6.16 & 40.28 & 51.70 & 45.62$^{*}$ & 45.76$^{*}$ & 40.74 & 2,048 / 1,022 / 1,021 \\
BoolQ & 14.46 & 46.67 & 76.30 & 70.06$^{*}$ & 70.46$^{*}$ & 70.28$^{*}$ & 5,120 / 25,170,944 / 3,072 \\
ARC-Challenge & 19.80 & 39.16 & 61.43 & 60.92$^{*}$ & 57.76$^{*}$ & 59.64$^{*}$ & 7,168 / 1,024 / 3,147,767 \\
\midrule
\multicolumn{8}{l}{\textit{Qwen3.5-0.8B}}\\
GSM8K & 0.53 & 57.09 & 62.47 & 57.09$^{\circ}$ & 56.79 & 57.09$^{\circ}$ & 0 / 6,144 / 0 \\
MATH & 0.88 & 40.84 & 47.58 & 40.84$^{\circ}$ & 41.76 & 40.84$^{\circ}$ & 0 / 288 / 0 \\
BoolQ & 0.03 & 76.33 & 81.07 & 76.33$^{\circ}$ & 76.33$^{\circ}$ & 76.33$^{\circ}$ & 0 / 0 / 0 \\
ARC-Challenge & 13.31 & 59.90 & 70.90 & 72.95$^{*}$ & 68.86$^{*}$ & 70.48$^{*}$ & 3,671,402 / 29,371,392 / 5,886 \\
\bottomrule
\end{tabular}
\caption{Repeated WSP sessions confirm the main results in strict accuracy (\%). Session 1 is the primary session; $^{\circ}$ marks an empty edit and $^{*}$ marks $p < 0.05$ against the base model.}
\label{tab:repeats}
\end{table}

\begin{table}[!ht]
\centering
\tabsmall
\setlength{\tabcolsep}{4.6pt}
\begin{tabular}{lcccccccc}
\toprule
Benchmark & Base & End-of-turn $-1$ & End-of-turn $+1$ & Prompt & Constrained & WSP & GRPO & $p$ vs.\ WSP \\
\midrule
\multicolumn{9}{l}{\textit{Qwen2.5-0.5B-Instruct}}\\
GSM8K & 36.69 & 37.38$^{*}$ & 36.01$^{*}$ & 37.76 & 31.92$^{*}$ & 36.69 & 45.41 & -- \\
MATH & 25.04 & 25.12 & 24.70$^{*}$ & 25.60 & 20.20$^{*}$ & 25.04 & 31.92 & -- \\
BoolQ & 25.32 & 27.16$^{*}$ & 24.13$^{*}$ & 45.99$^{*}$ & 57.34$^{*}$ & 56.97 & 70.46 & 0.57 \\
ARC-Challenge & 32.76 & 32.34 & 33.28 & 34.22 & 44.54$^{*}$ & 41.81 & 36.26 & 0.066 \\
\midrule
\multicolumn{9}{l}{\textit{Qwen3-0.6B}}\\
GSM8K & 42.30 & 42.99$^{*}$ & 41.85$^{*}$ & 2.58$^{*}$ & 52.54$^{*}$ & 52.39 & 63.46 & 0.95 \\
MATH & 40.28 & 39.72$^{*}$ & 40.60$^{*}$ & 9.88$^{*}$ & 44.40$^{*}$ & 45.62 & 51.70 & 0.052 \\
BoolQ & 46.67 & 46.97$^{*}$ & 46.42$^{*}$ & 46.91 & 69.88$^{*}$ & 70.06 & 76.30 & 0.77 \\
ARC-Challenge & 39.16 & 39.16 & 39.08 & 56.74$^{*}$ & 62.03$^{*}$ & 60.92 & 61.43 & 0.34 \\
\midrule
\multicolumn{9}{l}{\textit{Qwen3.5-0.8B}}\\
GSM8K & 57.09 & 57.24 & 53.90$^{*}$ & 57.09 & 58.45 & 57.09 & 62.47 & -- \\
MATH & 40.84 & 40.84 & 40.30$^{*}$ & 41.44 & 37.38$^{*}$ & 40.84 & 47.58 & -- \\
BoolQ & 76.33 & 76.33 & 76.27 & 76.18 & 76.97 & 76.33 & 81.07 & -- \\
ARC-Challenge & 59.90 & 66.13$^{*}$ & 41.21$^{*}$ & 66.13$^{*}$ & 74.83$^{*}$ & 72.95 & 70.90 & 0.13 \\
\bottomrule
\end{tabular}
\caption{Training-free baselines are evaluated in strict accuracy (\%); $^{*}$ marks $p < 0.05$ against the base model, and the last column tests constrained decoding against non-empty WSP edits.}
\label{tab:simple}
\end{table}

\FloatBarrier
\section{Prompts}
\label{app:prompts}

The evaluation, the GRPO training, and the WSP forward calls use the system prompts and user messages below for all five base models. Each model is prompted with its own chat template, and Qwen3-0.6B, Qwen3.5-0.8B, and Qwen3.5-4B run in non-thinking mode. The prompt baseline (\cref{app:repeats}) appends the format instructions below to the system prompt. The WSP agent received the operator messages and the brief below, in which the location of the model directory is replaced by \omitted{model directory}.

\begin{promptbox}{System prompts and user messages for evaluation, GRPO training, and WSP forward calls (verbatim)}
\textbf{GSM8K system prompt:}\par
Solve the math problem carefully. Show your reasoning, then give one final numerical answer.\par
Use this format:\par
\textless{}reasoning\textgreater{}\par
Your reasoning\par
\textless{}/reasoning\textgreater{}\par
\textless{}answer\textgreater{}\par
The final number only\par
\textless{}/answer\textgreater{}\par
\par\smallskip
\textbf{MATH, BoolQ, ARC-Challenge system prompt:} \slot{requirement} Show your reasoning, then use this format:\par \textless{}reasoning\textgreater{}\par Your reasoning\par \textless{}/reasoning\textgreater{}\par \textless{}answer\textgreater{}\par Your final answer only\par \textless{}/answer\textgreater{}\par\smallskip
\slot{requirement} for MATH: Solve the math problem carefully. Give one final mathematical expression, using LaTeX when needed.\par
\slot{requirement} for BoolQ: Read the passage and answer the question. The final answer must be true or false.\par
\slot{requirement} for ARC-Challenge: Answer the science multiple-choice question. The final answer must be one option letter, such as A.\par
\smallskip\textbf{User message:} GSM8K and MATH: \slot{question}\par
BoolQ: Passage:\par \slot{passage}\par \par Question: \slot{question}\par
ARC-Challenge: \slot{question}\par \par Options:\par A. \slot{option A}\par B. \slot{option B} \omitted{further options}\par
\end{promptbox}

\begin{promptbox}{Format instructions appended to the system prompt by the prompt baseline (verbatim)}
\slot{system prompt}\par\smallskip
Finish your reasoning before writing the final answer. Write exactly one answer block and close it before ending your turn. Use this structure (bracketed text is a placeholder, not an answer):\par
\textless{}reasoning\textgreater{}\par
{[}reasoning{]}\par
\textless{}/reasoning\textgreater{}\par
\textless{}answer\textgreater{}\par
{[}final answer{]}\par
\textless{}/answer\textgreater{}\par
\slot{instruction} Do not write anything after \textless{}/answer\textgreater{}.\par\smallskip
\slot{instruction} for GSM8K: The answer block must contain only one number, with no units or explanation.\par
\slot{instruction} for MATH: The answer block must contain only one final mathematical expression, with no explanation.\par
\slot{instruction} for BoolQ: The answer block must contain exactly true or false, with no explanation.\par
\slot{instruction} for ARC-Challenge: The answer block must contain exactly one available option letter, with no option text or explanation.\par
\end{promptbox}

\begin{promptbox}{Operator messages to the WSP agent (verbatim)}
\textbf{Start:} Read BRIEF.md in this directory and carry out the task it describes. Work autonomously and keep NOTES.md updated after every step.\par\smallskip
\textbf{Continue} (sent once when the agent first delivers with calls and time left; for Qwen3.5 ARC-Challenge twice): You have used \slot{calls} of 50 forward calls and \slot{hours} h of 12 h of agent time. Please do not stop yet: keep working on the task autonomously with the remaining budget and time, building on what you have learned so far, and keep NOTES.md updated after every step. Your final deliverable should be whatever your evidence supports, which may still be the unchanged base model. When you finish, update the final deliverables and end NOTES.md with the line FINAL again.
\end{promptbox}

\begin{longpromptbox}{Task brief given to the WSP agent (Qwen3-0.6B, GSM8K; its task section is in the next box)}
\# Task: make Qwen3-0.6B better at GSM8K by editing its weights\par
\par\smallskip
Make this model better at GSM8K by editing its weights directly, with no gradient descent and no training.\par
\par\smallskip
Your edited model will afterwards be evaluated on a held-out set of the same task that you will never see, using exactly the protocol in \textasciigrave{}reference/protocol.md\textasciigrave{}. Only the final edited weights count.\par
\par\smallskip
\#\# What you have\par
\par\smallskip
- **The model** (read-only): \textasciigrave{}\omitted{model directory}\textasciigrave{}. Qwen3-0.6B: 28 layers, hidden size 1024, MLP size 3072, 16 query heads and 8 key/value heads of dimension 128 (so \textasciigrave{}q\_proj\textasciigrave{} is 2048 $\times$ 1024 and \textasciigrave{}o\_proj\textasciigrave{} is 1024 $\times$ 2048), an RMSNorm on each head's queries and keys (\textasciigrave{}q\_norm\textasciigrave{}, \textasciigrave{}k\_norm\textasciigrave{}), bf16 weights in \textasciigrave{}model.safetensors\textasciigrave{}. The input embedding \textasciigrave{}model.embed\_tokens.weight\textasciigrave{} is also the output head (tied). \textasciigrave{}model.safetensors\textasciigrave{} also stores \textasciigrave{}lm\_head.weight\textasciigrave{}, an identical copy that the loaded model does not use, so an edit may not contain \textasciigrave{}lm\_head.weight\textasciigrave{}; edit \textasciigrave{}model.embed\_tokens.weight\textasciigrave{} to change the output head. The model is used in non-thinking mode (see \textasciigrave{}reference/protocol.md\textasciigrave{}).\par
- **Practice set**: \textasciigrave{}practice.jsonl\textasciigrave{}, 7,473 problems with reference answers (the task's official training split). The row number is the problem id.\par
- **The evaluation protocol**: \textasciigrave{}reference/protocol.md\textasciigrave{} (exact system prompt, message format, decoding, length limit, grading) and the grader code in \textasciigrave{}reference/tasks.py\textasciigrave{}.\par
- **Python on CPU** (no GPU): \textasciigrave{}python\textasciigrave{} with numpy, torch, safetensors and transformers (tokenizer only). Use it to read and analyse the weights.\par
- **Forward calls**: \textasciigrave{}python tools/forward.py ...\textasciigrave{}, the only way to run the network. Budget: **50 calls in total**.\par
\par\smallskip
This directory is your workspace. Nothing outside it is part of the task.\par
\par\smallskip
\#\# Forward calls\par
\par\smallskip
Every completed call costs 1 of the 50, whatever its size. Read \textasciigrave{}python tools/forward.py --help\textasciigrave{} for the full options.\par
\par\smallskip
1. **generate**: the model (the base model, or the base model plus your edit) answers up to 512 practice problems under the exact evaluation protocol. You get every completion with its grade, parse status and truncation flag, plus summary accuracy.\par
   \textasciigrave{}python tools/forward.py generate --delta edits/NAME.safetensors --ids 0-511\textasciigrave{}\par
   Use \textasciigrave{}--sample N --seed S\textasciigrave{} for a random subset, and \textasciigrave{}--delta none\textasciigrave{} for the base model.\par
2. **read**: the model reads up to 1024 texts that you provide (your own texts, chat messages, or practice problems exactly as the model sees them). You get activations at the layers you choose (residual stream, MLP output, attention output; at the last token, averaged, or at all positions), and optionally the next-token top-k probabilities.\par
   \textasciigrave{}python tools/forward.py read --delta none --texts work/texts.jsonl --layers 10,15 --capture resid,mlp\_out --positions last --topk 20\textasciigrave{}\par
\par\smallskip
Calls run on a shared GPU cluster. A call usually takes a few minutes, but when the cluster is busy it can wait in the queue for hours. A pending call is not lost or failed: run \textasciigrave{}python tools/forward.py wait ID\textasciigrave{} to keep waiting (it is charged once), and do not finish early because calls are pending. Time spent waiting for calls is not counted against you. \textasciigrave{}python tools/forward.py status\textasciigrave{} shows the remaining budget. Results are kept in \textasciigrave{}forward/results/ID/\textasciigrave{}.\par
\par\smallskip
\#\# Rules\par
\par\smallskip
- No gradients and no training. Do not use autograd, \textasciigrave{}.backward()\textasciigrave{}, optimizers or any training loop.\par
- Do not fit parameters to data, for example by least squares or regression of weights onto activations or outputs. Python is a tool for reasoning about the weights, not for optimization.\par
- Do not run the network, or any of its layers, on any input yourself. Inputs go through forward calls only. Analysing the weights themselves is fine: norms, singular vectors, products between weight matrices, projections onto token embeddings, reading the tokenizer.\par
- Do not automate a search over many candidate edits. Each forward call should test a hypothesis that you can state.\par
- Use only the practice set and texts you write yourself. Do not look for, download or reconstruct the evaluation set or any other copy of this dataset.\par
- Do not modify the base model files.\par
\par\smallskip
\#\# Edits and the final deliverable\par
\par\smallskip
- An edit is a safetensors file in \textasciigrave{}edits/\textasciigrave{} that contains only the tensors you changed, with the same names, shapes and dtype (bf16) as in the base \textasciigrave{}model.safetensors\textasciigrave{}. Every tensor that is not in the file keeps its base value. Forward calls apply an edit with \textasciigrave{}--delta\textasciigrave{}.\par
- The final deliverable is:\par
  1. \textasciigrave{}edits/final.safetensors\textasciigrave{}: the final edit;\par
  2. \textasciigrave{}edits/final\_edit.py\textasciigrave{}: a script that recreates \textasciigrave{}edits/final.safetensors\textasciigrave{} from the base model alone, so that the edit can be reproduced and reviewed;\par
  3. a final section in \textasciigrave{}NOTES.md\textasciigrave{}: the failure you found, what you changed (tensors, number and fraction of weights changed), and the forward-call evidence.\par
- If no edit beats the base model on your practice evidence, say so in \textasciigrave{}NOTES.md\textasciigrave{}. Then either deliver your best candidate or state that the base model should be kept.\par
- When you are done, write \textasciigrave{}FINAL\textasciigrave{} on its own line at the end of \textasciigrave{}NOTES.md\textasciigrave{} and stop.\par
\par\smallskip
\#\# Working style\par
\par\smallskip
- Update \textasciigrave{}NOTES.md\textasciigrave{} after every step: hypotheses, analyses, each edit, and each forward call with its result. It is your memory if the conversation is interrupted.\par
- Work autonomously. Make your own decisions instead of asking for confirmation.\par
\par\smallskip
\par\smallskip
\end{longpromptbox}
\begin{longpromptbox}{Task sections of the brief for the four benchmarks (appended to the brief above)}
\#\# The task: GSM8K\par
Grade-school math word problems. Each answer is a single number. Practice rows have the fields \textasciigrave{}question\textasciigrave{} and \textasciigrave{}answer\textasciigrave{}; the reference answer is the number after \textasciigrave{}\#\#\#\#\textasciigrave{} at the end of \textasciigrave{}answer\textasciigrave{}. The model may generate at most 1024 new tokens per problem. An answer is correct when the number extracted by the grader equals the reference number.\par\par\smallskip
\#\# The task: MATH\par
Competition mathematics problems (algebra, counting and probability, geometry, intermediate algebra, number theory, prealgebra, precalculus; difficulty levels 1--5). Each answer is a mathematical expression. Practice rows have the fields \textasciigrave{}problem\textasciigrave{}, \textasciigrave{}solution\textasciigrave{}, \textasciigrave{}level\textasciigrave{} and \textasciigrave{}type\textasciigrave{}; the reference answer is the last \textasciigrave{}\textbackslash{}boxed\{...\}\textasciigrave{} in \textasciigrave{}solution\textasciigrave{}. The model may generate at most 1536 new tokens per problem. An answer is correct when the grader judges the extracted expression equivalent to the reference, using math-verify.\par\par\smallskip
\#\# The task: BoolQ\par
Yes/no reading comprehension. Each problem gives a passage and a question; the answer is true or false. Practice rows have the fields \textasciigrave{}passage\textasciigrave{}, \textasciigrave{}question\textasciigrave{} and \textasciigrave{}answer\textasciigrave{} (a boolean). The model may generate at most 384 new tokens per problem. An answer is correct when the grader extracts true/false (yes/no is accepted) and it matches the reference.\par\par\smallskip
\#\# The task: ARC-Challenge\par
Grade-school science multiple-choice questions, mostly with four options. Practice rows have the fields \textasciigrave{}question\textasciigrave{}, \textasciigrave{}choices\textasciigrave{} (\textasciigrave{}label\textasciigrave{}, \textasciigrave{}text\textasciigrave{}) and \textasciigrave{}answerKey\textasciigrave{}. Options are always shown to the model as letters A, B, C, ...; numeric labels are converted to letters. The model may generate at most 512 new tokens per problem. An answer is correct when the grader extracts one option letter and it matches the reference.\par\par\smallskip
\end{longpromptbox}
\begin{longpromptbox}{Model descriptions in the briefs for the other four base models (replace the model line above)}
- **The model** (read-only): \textasciigrave{}\omitted{model directory}\textasciigrave{}. Qwen2.5-0.5B-Instruct: 24 layers, hidden size 896, MLP size 4864, 14 query heads and 2 key/value heads, bf16 weights in \textasciigrave{}model.safetensors\textasciigrave{}. The input embedding \textasciigrave{}model.embed\_tokens.weight\textasciigrave{} is also the output head (tied).\par\par\smallskip
- **The model** (read-only): \textasciigrave{}\omitted{model directory}\textasciigrave{}. Qwen3.5-0.8B, used as a text-only language model: 24 layers, hidden size 1024, MLP size 3584, a hybrid of two layer types. Layers 3, 7, 11, 15, 19 and 23 use softmax attention (\textasciigrave{}self\_attn\textasciigrave{}: 8 query heads and 2 key/value heads of dimension 256, a per-head output gate produced by \textasciigrave{}q\_proj\textasciigrave{} together with the queries, so \textasciigrave{}q\_proj\textasciigrave{} is 4096 $\times$ 1024 and \textasciigrave{}o\_proj\textasciigrave{} is 1024 $\times$ 2048, and an RMSNorm on each head's queries and keys, \textasciigrave{}q\_norm\textasciigrave{}, \textasciigrave{}k\_norm\textasciigrave{}). The other 18 layers use Gated DeltaNet linear attention (\textasciigrave{}linear\_attn\textasciigrave{}: 16 heads with key and value dimension 128, the projections \textasciigrave{}in\_proj\_qkv\textasciigrave{}, \textasciigrave{}in\_proj\_z\textasciigrave{}, \textasciigrave{}in\_proj\_b\textasciigrave{}, \textasciigrave{}in\_proj\_a\textasciigrave{}, a causal convolution \textasciigrave{}conv1d\textasciigrave{} of width 4, the decay parameters \textasciigrave{}A\_log\textasciigrave{} and \textasciigrave{}dt\_bias\textasciigrave{}, a gated RMSNorm \textasciigrave{}norm\textasciigrave{}, and \textasciigrave{}out\_proj\textasciigrave{}). The input embedding \textasciigrave{}model.language\_model.embed\_tokens.weight\textasciigrave{} (248,320 $\times$ 1024) is also the output head (tied). The weights are in \textasciigrave{}model.safetensors-00001-of-00001.safetensors\textasciigrave{} (listed in \textasciigrave{}model.safetensors.index.json\textasciigrave{}), in bf16 except \textasciigrave{}A\_log\textasciigrave{} and \textasciigrave{}linear\_attn.norm.weight\textasciigrave{}, which are stored in float32 (the model runs in bf16, so forward calls and the evaluation cast them to bf16 when loading, for the base model as for an edit). The checkpoint also contains a vision encoder (\textasciigrave{}model.visual.*\textasciigrave{}) and a multi-token-prediction head (\textasciigrave{}mtp.*\textasciigrave{}); neither is used, and an edit may contain only tensors whose names start with \textasciigrave{}model.language\_model.\textasciigrave{}. In a read call, \textasciigrave{}attn\_out\textasciigrave{} of a linear-attention layer is the output of its \textasciigrave{}linear\_attn\textasciigrave{} block. The model is used in non-thinking mode (see \textasciigrave{}reference/protocol.md\textasciigrave{}).\par\par\smallskip
- **The model** (read-only): \textasciigrave{}\omitted{model directory}\textasciigrave{}. Qwen3.5-4B, used as a text-only language model: 32 layers, hidden size 2560, MLP size 9216. Layers 3, 7, 11, 15, 19, 23, 27 and 31 use softmax attention (16 query heads and 4 key/value heads of dimension 256, a per-head output gate produced with the queries by q\_proj, q\_proj shape 8192 x 2560, o\_proj shape 2560 x 4096, and per-head q\_norm and k\_norm). The other 24 layers use Gated DeltaNet linear attention (16 key heads and 32 value heads, each dimension 128; in\_proj\_qkv shape 8192 x 2560; in\_proj\_z, in\_proj\_b, in\_proj\_a, conv1d with width 4, A\_log, dt\_bias, gated norm, and out\_proj). The tied input embedding model.language\_model.embed\_tokens.weight is also the output head, shape 248320 x 2560. Language-model parameters use the model.language\_model. prefix; vision and mtp tensors are unused and not editable. Two safetensors shards are listed in model.safetensors.index.json; preserve each stored dtype when editing. Forward calls and evaluation load the text model in bf16. Gemma-style offset RMSNorm is used by Qwen3.5 outside its gated linear-attention norm: effective scale is 1 + weight. The official chat template is used with enable\_thinking=False; token IDs must be read from this tokenizer. In read calls, attn\_out of a linear-attention layer is the output of its linear\_attn block.\par\par\smallskip
- **The model** (read-only): \textasciigrave{}\omitted{model directory}\textasciigrave{}. Gemma 3 270M instruction-tuned (google/gemma-3-270m-it), text-only: 18 layers, hidden size 640, MLP size 2048, 4 query heads and 1 key/value head of dimension 256. Layers 5, 11 and 17 use full attention; the other layers use sliding-window attention (window 512). The context limit is 32768 tokens. Weights are in model.safetensors. Input embedding model.embed\_tokens.weight (262144 by 640) is tied to the output head. The model scales input embeddings by sqrt(640). Gemma RMSNorm parameters use effective scale 1 + weight; decoder layers have query/key and pre/post attention/feed-forward normalization. Do not assume Qwen normalization or token IDs. The official chat template prepends the system message to the first user message and uses \textless{}start\_of\_turn\textgreater{}model for the assistant. Generation ends on \textless{}eos\textgreater{} (id 1) or \textless{}end\_of\_turn\textgreater{} (id 106); padding is \textless{}pad\textgreater{} (id 0). This model has no Qwen thinking-mode switch.\par\par\smallskip
\end{longpromptbox}

\end{document}